# Memory and Recall of Color Images Using Neural Networks-2

## - On the Recall of Learned and Memorized Images with Missing Parts Using a Cue-Ball Model -

**Hiroshi Inazawa**

*Center for Education in Information Systems, Kobe Shoin Women’s University*[1]*,*
*1-2-1 Shinohara-Obanoyama, Nada Kobe 657-0015, Japan.*
E-mail: inazawa706@gmail.com

Keywords: Cue Ball–Recall Net, Missing Parts Images, Different Image Sizes, Multi Image Learning and Recall, Associative Memory, Neural Networks

### Abstract

This paper is a follow up to our previous study on image learning and recall using the Cue Ball-Recall Net system, reported in “Memory and Recall of Color Images Using Neural Networks-1” [1]. In previous paper [1], color images of various sizes were used to learn and to memorize to the "Cue Ball-Recall Net" system; the study then examined whether the system could correctly recall these images when they were presented again. In the study [1], we reported the recall of images in their complete form, with no missing portions (100% of the original image). In the present study, we investigate how the Cue Ball-Recall Net system recalls images when a portion of the previously learned and memorized image is missing. Associative memory models are generally expected to recall complete information from partial input. Since the proposed Cue Ball-Recall Net system [2–7] is also an associative memory model, its ability to recall a complete image from partial information is considered an important function. The results demonstrate that the Cue Ball-Recall Net system can reconstruct a complete image from partial information. It should be noted, however, in some cases, the system produced incorrect reconstructions, depending on the image presented.

## 1. Introduction

This paper is a follow up to our previous study on image learning and recall using the Cue Ball-Recall Net system, reported in “Memory and Recall of Color Images Using Neural Networks-1” [1]. In study [1], ten color images of different sizes [8] were learned and memorized using ten Cue neurons[2] and up to 360,000 Recall neurons, each representing an image. After the learning and memory of the images, we examined whether the Cue neurons that stored these images would respond accurately when those images were presented to the "Cue Ball-Recall Net" system. As a result, while the recall judgement has been accurate for nine of the images, an incorrect judgement occurred for the fifth image, 4.bmp. In general, information learned and memorized by a neural network is distributed across a large number of synaptic connections, making it quite difficult to interpret. Consequently, it may be challenging to definitively identify this cause in a quantitative manner. At present, our qualitative interpretation is that the incorrect recall may have resulted from the system misidentifying visually similar regions, such as the sky in image 4.bmp, during the recall process. Regarding this issue, this paper explores the method introduced below.

[1] I was affiliated with Kobe Shoin Women's University but retired upon reaching the mandatory retirement age at the end of March 2025. Please note that as of April 2025, the university has been renamed "Kobe Shoin University."

[2] The grandmother cell hypothesis has been proposed, in which a single neuron is responsible for memory.

Since the “Cue Ball-Recall Net” system in this study is treated as a type of associative memory model [1–7, 10–17], a key aspect of its functionality lies in its ability to recall an original image based solely on partial information, rather than requiring a complete input. In this study, to investigate the process of reconstructing an image from partial input, we provided the system with a portion of the learned and memorized images, amounting to 36% and 64% of the total area, and examined the resulting reconstruction. Specifically, we prepared nine different partial views, such as the right-hand edge or the top edge of the image (see Appendices B1–B9). The images used for learning and memorize have been complete, original images with no missing parts (100% of the original images which are presented Appendix A). Furthermore, all image processing in the present study has been conducted by converting the pixel values of color images into digital values.

Since the details of the model and the algorithms used for learning and recall have already been described in detail in [1], Section 2 provides only a brief overview of the model and the simulation methods used in this study. Section 3 reports detailed simulation results concerning image recall when 36% of the image is presented. The final section, Section 4, presents conclusions and a discussion. Additionally, the discussion in Section 4 covers details regarding cases where 64% of the image is presented.

## 2. A brief overview of the model and the simulation

The basic architecture of the system is shown in Figure.1. It consists of Cue neurons in the Cue Ball, which stores memories, and Recall neurons that form the Recall Net and display images. The number of Recall neurons required varies depending on the size of the image.

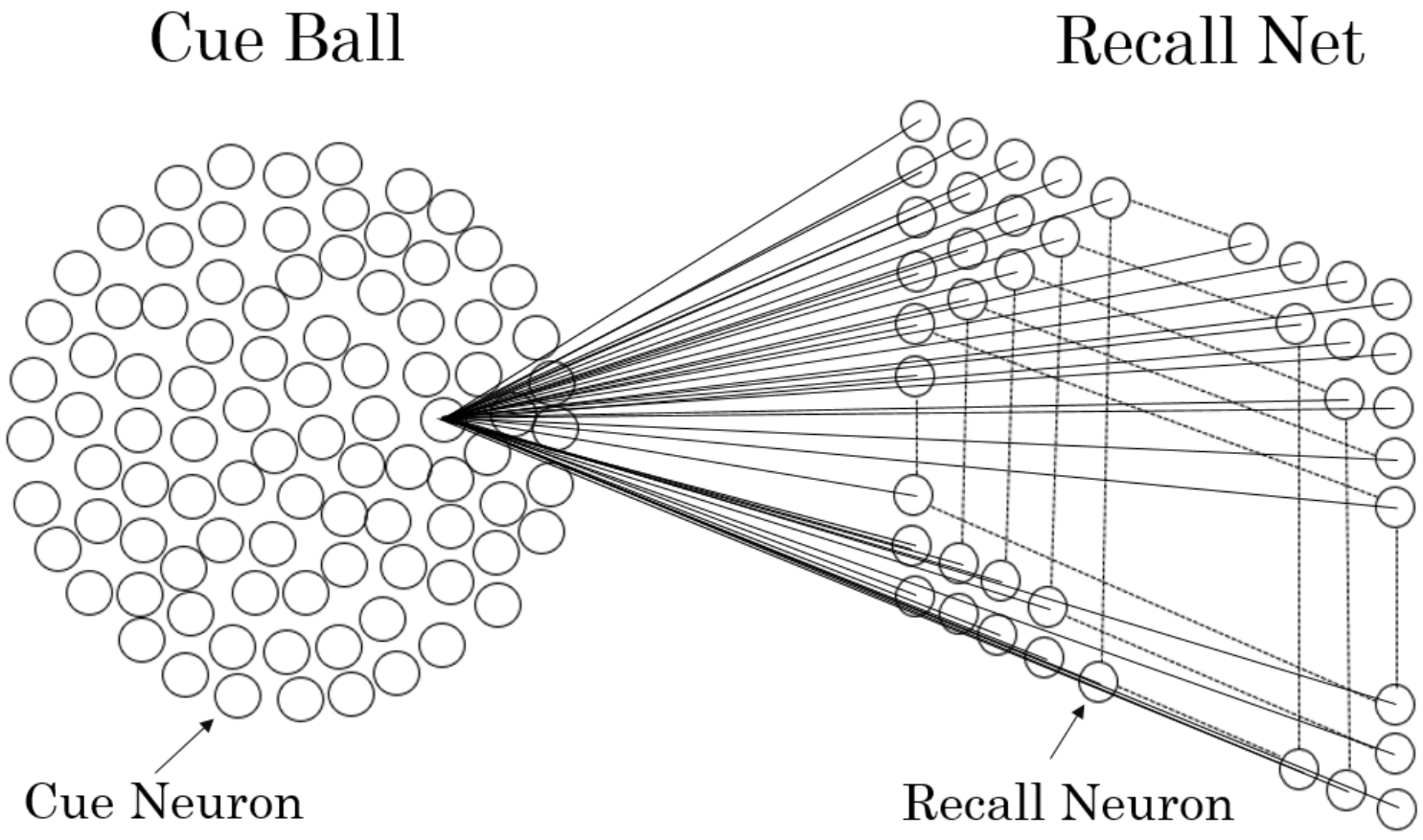

Figure.1: Basic architecture of the Cue Ball-Recall Net system. Each Cue neuron in the Cue Ball is connected to all Recall neurons in the Recall Net. A single Cue neuron learns and memorizes one color image displayed in the Recall Net, represented by its digital pixel values.

Since ten color images were used in this study, ten Cue neurons have been required. Furthermore, because the Recall Net serves to display images, it must contain a sufficient number of Recall neurons to accommodate the image with the largest number of pixels among the ten images. The largest image contains 360,000 pixels;

therefore, the Recall Net requires 360,000 Recall neurons. Because missing portions are also represented as white pixels, requiring neurons to represent the entire image. The connections between the neurons in the Cue Ball and those in the Recall Net are briefly described below. Each Cue neuron is connected to every Recall neuron in the Recall Net. Furthermore, each Cue neuron is bidirectionally connected to each of its corresponding Recall neurons. On the other hand, there are no interconnections among the Cue neurons within the Cue Ball. Similarly, the Recall neurons within the Recall Net are not interconnected with one another. Regarding the learning method, each neuron employs standard gradient descent (GDM) [14–16, 18, 19].

For now, we briefly describe the learning procedures. First, we explain the learning process of the Recall neurons, followed by that of the Cue neurons. In the learning process of the Recall neurons, the data representing a single digitally encoded color image are first input to the individual Recall neurons in the Recall Net. Learning is performed using these data and the GDM. This completes the learning process for the recall neurons. Below, these explanations are described in somewhat greater detail using mathematical formulas. First, the input-output relationship between the cue neurons and the recall neurons is presented below.

$$y_j^p = w_{ji}^p x_i^p \ , \qquad j = 0 \sim R - 1 \tag{1}$$

where, $p$ denotes the image number, $y_j^p$ represents the output of the $j$-th Recall neuron, $x_i^p$ represents the input from the $i$-th Cue neuron, and $w_{ji}^p$ denotes the connection weight from the $i$-th Cue neuron to the $j$-th Recall neuron. $R$ denotes the number of Recall neurons in the Recall Net, which corresponds to the number of pixels in the image. Note that the summation over “$i$” is not performed in Equitation (1); therefore, there is only one value of “$i$” for each image. Next, the error function $E^p$, which is used in the learning process of the Recall neurons, is defined as follows:

$$E^p \equiv \frac{1}{2} \sum_{j=0}^{R-1} \left( d_j^p - y_j^p \right)^2 \ , \tag{2}$$

where, $d_j^p$ denotes the $j$-th digital pixel value of the image presented to the Recall Net. The connection weight $w_{ji}^p$ is updated using the gradient descent method (GDM) according to the following equation:

$$\begin{aligned}
& w_{ji}^p(t+1) = w_{ji}^p(t) + \Delta w_{ji}^p(t) \, , \\
& \Delta w_{ji}^p(t) = -\varepsilon_W \frac{\partial E^p}{\partial w_{ji}^p(t)} = \varepsilon_W \left( d_j^p - y_j^p(t) \right) x_i^p(t) \quad ,
\end{aligned} \tag{3}$$

where, $t$ denotes the update step, and $\varepsilon_W$ is the learning rate. The initial value of $w_{ji}^p$ at $t = 0$ is set to 1.0. Furthermore, the input signal $x_i^p$ from the $i$-th Cue neuron being learned is set to 1.0 (i.e., $x_i^p \equiv 1.0$). Setting $\varepsilon_W$ to 1.0, $w_{ji}^p$ can be rewritten as follows using Equations (1) and (3):

$$w_{ji}^p(t+1) = d_j^p \tag{4}$$

Furthermore, this allows $y_j^p$ can be expressed as follows:

$$y_j^p(t+1) = w_{ji}^p(t+1)x_i^p(t+1) = d_j^p \tag{5}$$

Therefore, it can be seen that after the learning of $w_{ji}^p$, the output value $y_j^p$ of the recall neuron becomes equal to the corresponding element value $d_j^p$ of the presented pattern. Next, we describe the learning process of the Cue neurons. The learning process for the connection weight $v_{ij}^p$, which represents the connection from the $j$-th Recall neuron to the $i$-th Cue neuron, is described below. The output of a Cue neuron, given the input $y_j^p$ from a Recall neuron, is defined as follows using the intermediate output $q_i^p$.

$$q_i^p = \sum_{j=0}^{R-1} v_{ij}^p y_j^p, \qquad p = 0 \sim N_P - 1 \tag{6}$$

where, $N_P (= 10)$ represents the number of stored patterns. In the following, we assume that an arbitrary image is presented to a Recall Net composed of learned recall neurons. The final output $x_i^p$ of the Cue neuron is then obtained using the $max$ function as follows:

$$x_i^p = max(q_i^p) = \begin{cases} 1.0 & \text{for } maximum\ of\ q_i^p \\ 0.0 & \text{for } others \end{cases} \tag{7}$$

The $max$ is defined as a function that returns the maximum value of its arguments, $q_i^p$, for $i = 0 \sim 9$. Next, the error function governing the learning process of the Cue neurons is defined as follows:

$$e^p \equiv \frac{1}{2} \sum_{i=0}^{N_p-1} \left(\theta - q_i^p\right)^2 \ , \tag{8}$$

where, $\theta$ is the teacher signal for the Cue neurons and is common to all Cue neurons. Next, we examine the update process of the connection weight $v_{ij}^p$ using the gradient descent method (GDM). This update process is carried out in a form similar to that of the connection weights $w_{ji}^p$ in Equation (3).

$$\begin{aligned} &v_{ij}^p(t'+1) = v_{ij}^p(t') + \varDelta v_{ij}^p(t')\,, \\ &\varDelta v_{ij}^p(t') = -\varepsilon_V \frac{\partial e^p}{\partial v_{ij}^p} = \varepsilon_V \left(\theta - q_i^p(t')\right) y_j^p(t')\,, \end{aligned} \tag{9}$$

where, $t'$ denotes the update step, and $\varepsilon_V$ is the learning rate. By substituting the input-output Equation (6) into the learning Equation (9) and further applying the normalization condition given below, we can show that the Cue neuron under consideration can learn the teacher signal $\theta$ for the pattern. Setting $\varepsilon_V$ to 1.0, $v_{ij}^p$ and $q_i^p$ can be rewritten as follows using Equations (6) and (7). Note that throughout the learning process, $y_j^p =$

$d_j^p$.

$$q_i^p(t'+1) = \sum_{l=0}^{R-1} v_{il}^p(t') d_l^p(t') \cdot ( 1.0 - \sum_{j=0}^{R-1} (d_j^p(t'))^2 + \theta \cdot \sum_{j=0}^{R-1} (d_j^p(t'))^2 \tag{10}$$

Furthermore, the following normalization condition is setting to the input digital value $d_j^p$.

$$normalize_d_j^p = d_j^p \Big/ \sum_{k=0}^{R-1} (d_k^p)^2 \tag{11}$$

Summing the elements of Equation (11) over the recall neurons yields the following result.

$$\sum_{j=0}^{R-1} (normalized_d_j^p)^2 \equiv 1.0 \tag{12}$$

From this point onward, we use $d_j^p$ to denote $normalize_d_j^p$ (i.e., $normalize_d_j^p \equiv d_j^p$). Accordingly, Equation (12) can be rewritten as follows.

$$\sum_{j=0}^{R-1} (d_j^p)^2 \equiv 1.0 \tag{13}$$

Using Equation (13), $q_i^p$ in Equation (10) can be expressed as follows.

$$q_i^p(t'+1) = \theta \ \ . \tag{14}$$

Thus, $q_i^p(t'+1)$ becomes equal to the teacher signal $\theta$, and the learning process of Cue neuron is completed.

## 3. Simulation of Recall using Missing Images

In this section, we investigate whether the original images [8] (see Appendix A) can be recalled when partially missing versions of the learned and memorized images are presented to the system. Since the algorithms for learning and recall have been described in detail in our previous paper [1], they are omitted here. For the images with missing portions, 36% of the entire image is displayed, while the remaining 64% is masked (filled with white). The basic layout is shown in Figure.2. First, the entire image is divided into a $5 \times 5$ grid, consisting of $25$ cells. Each cell represents 4% of the entire image. Based on this layout, nine different layer masks are provided. In this paper, these layer masks, which obscure parts of the image, are referred to as "missing-region filters."

| | | | | |
|---|---|---|---|---|
| 1 | 2 | 3 | 4 | 5 |
| 6 | 7 | 8 | 9 | 10 |
| 11 | 12 | 13 | 14 | 15 |
| 16 | 17 | 18 | 19 | 20 |
| 21 | 22 | 23 | 24 | 25 |

Figure.2: Basic layout for creating images with missing portions. The image is divided into a $5 \times 5$ grid (25 cells) in both the vertical and horizontal directions. Each cell represents 4% of the entire image.

Figure.3 shows nine types of “missing-region filters.” The light-blue areas represent the portions where the original image is displayed, acting, in a sense, like “windows” through which the image can be seen.

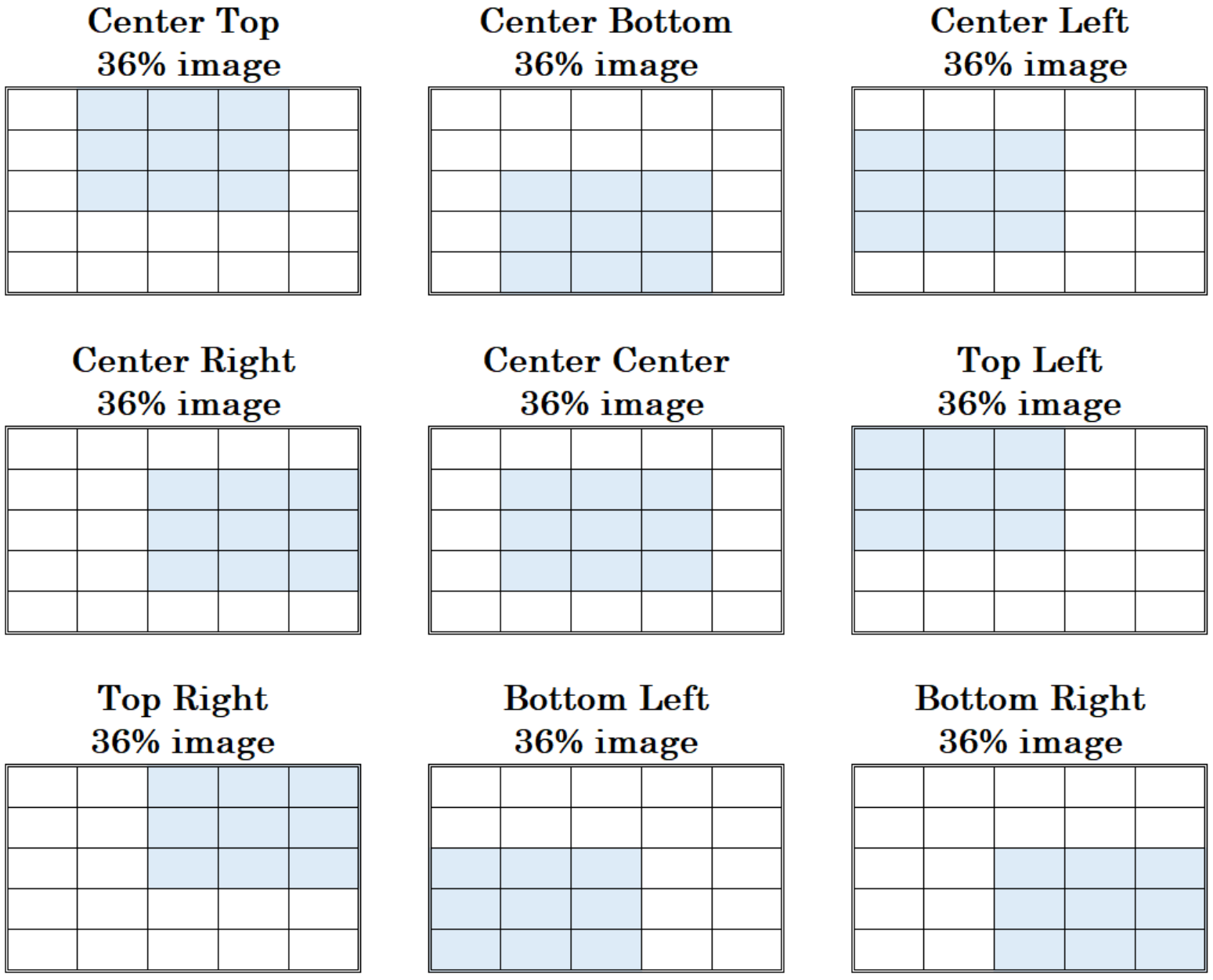

Figure.3: Layout of the missing-region filters. The light blue areas represent the windows through which the image is displayed. These areas account for 36% of the entire image, while the remaining 64% is filled with white.

In the following, we apply nine types of "missing-region filters" to each of the 10 images displayed in Recall Net and examine the corresponding output values of the Cue neurons. The actual incomplete images adapted the missing-region filters are provided in Appendices B1–B9. During the learning and recall simulation processes, after the connection weights $w_{ji}^{p}$ and $v_{ij}^{p}$ have been learned, one of the stored images is presented to the Recall Net. If the Cue neuron that has learned and stored that image can be identified, the original image can be accurately recalled by applying Equation (1) to that Cue neuron. In the simulation, the indices of the Cue neurons correspond to the image indices; this allows us to determine which image was presented and, based on which Cue neuron exhibits high output, whether the recall is correct. However, the system itself does not know which image is being presented to Recall Net, nor does it know which Cue neurons should respond as a result. Therefore, when an image is presented to Recall Net, the most critical information is which of the ten Cue neurons, having already completed the processes of learning and memory, respond to that input.

Show All100% image = SA100%
(Appendix A)

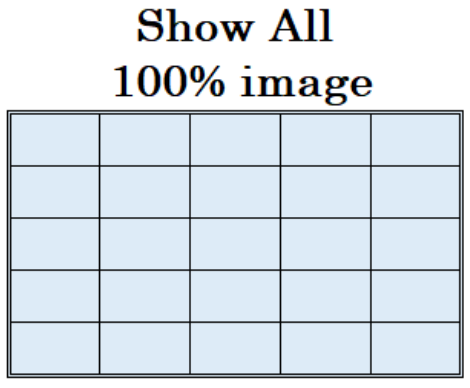

0.bmp

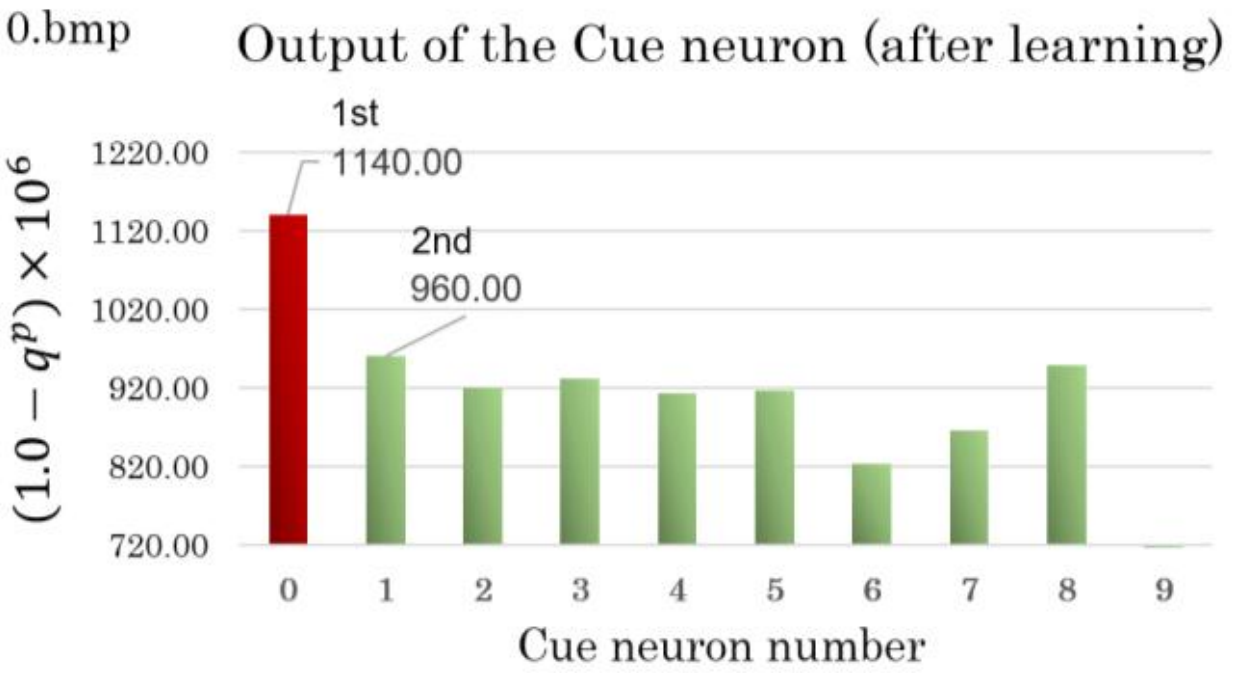

1.bmp

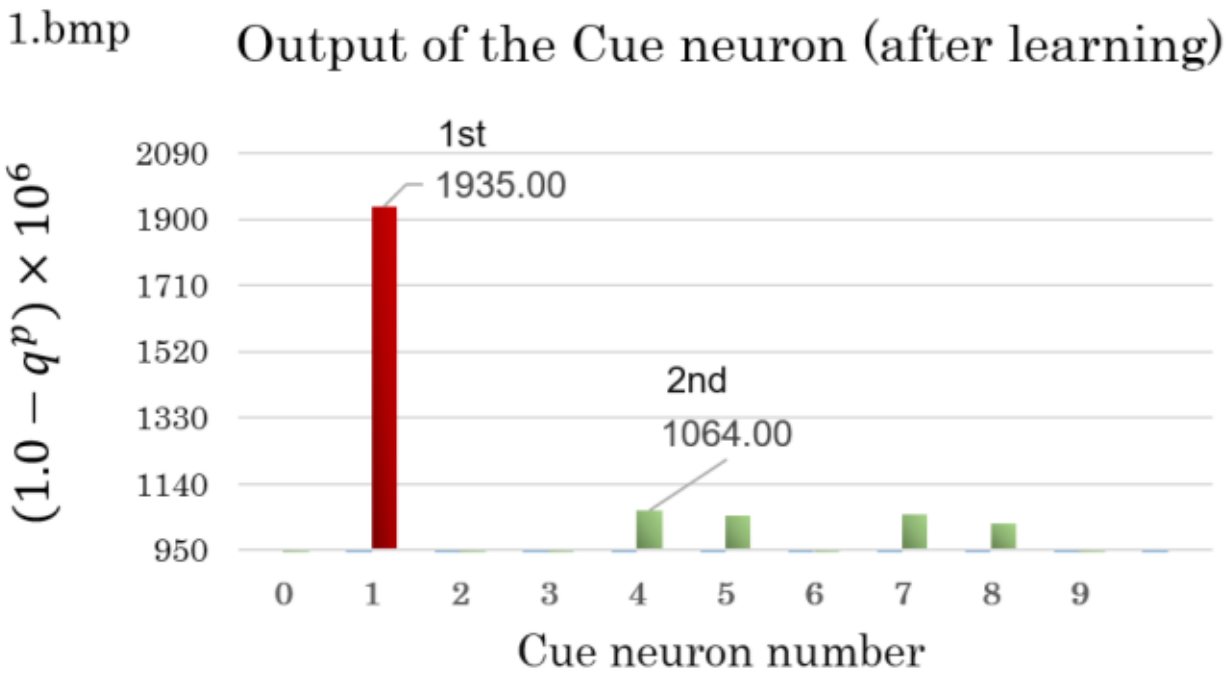

2.bmp

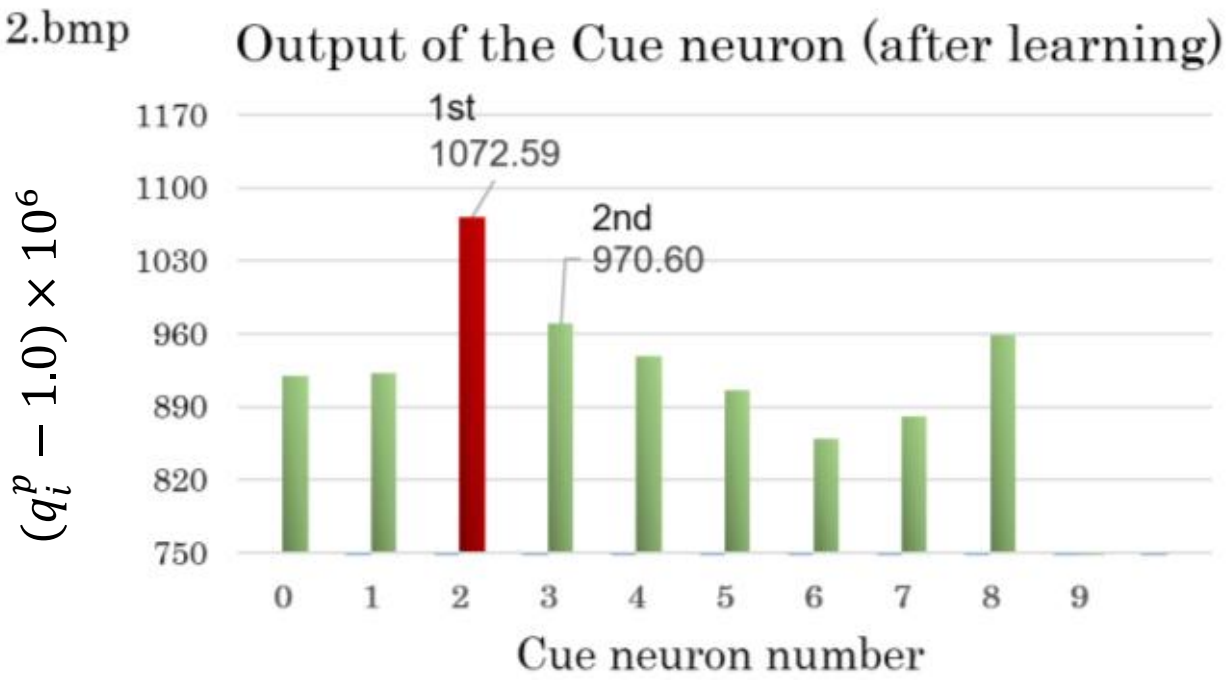

3.bmp

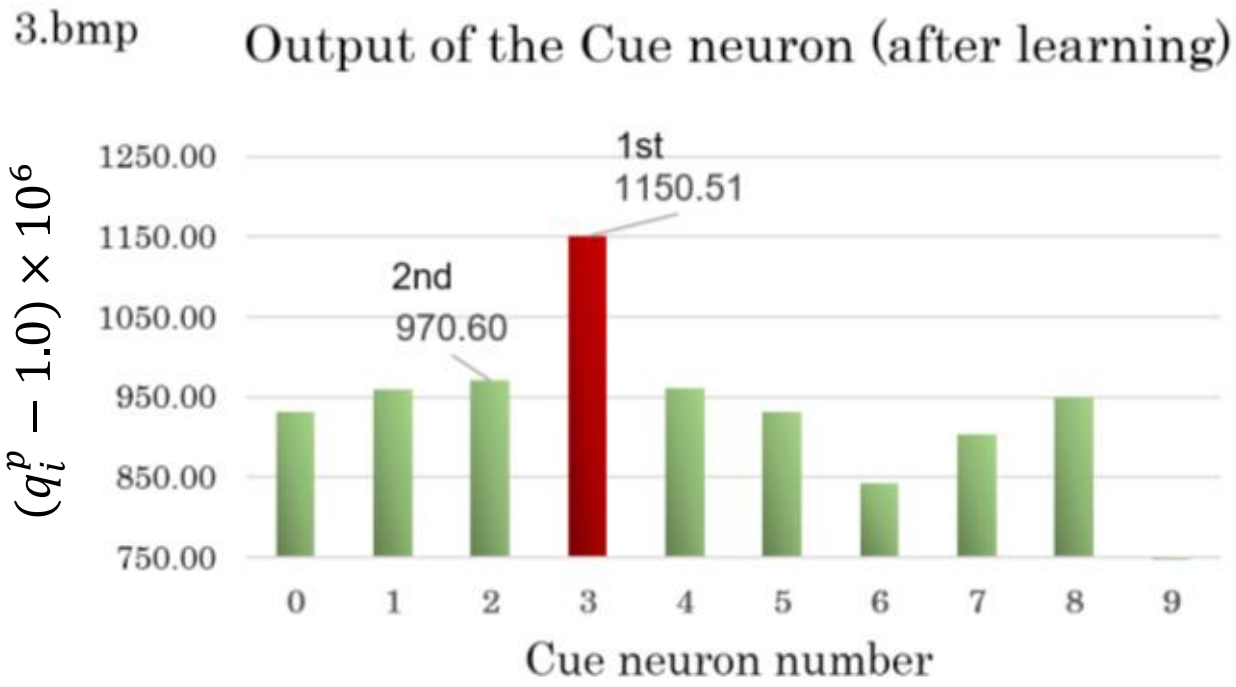

4.bmp

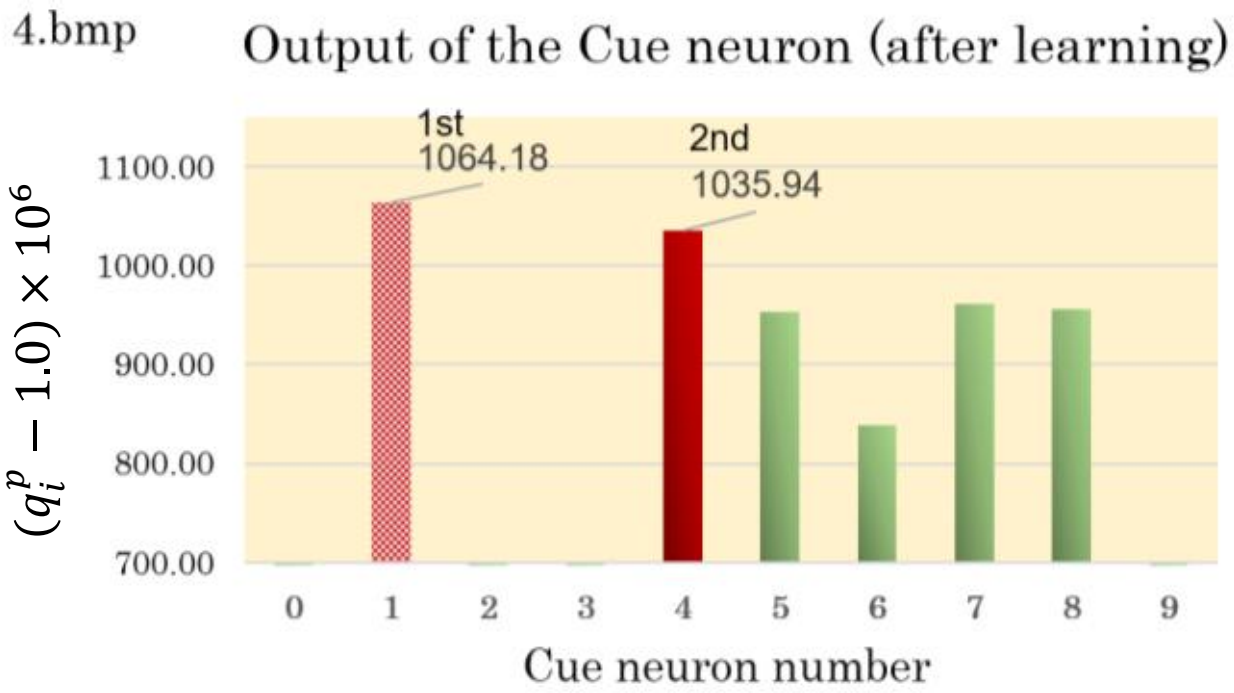

5.bmp

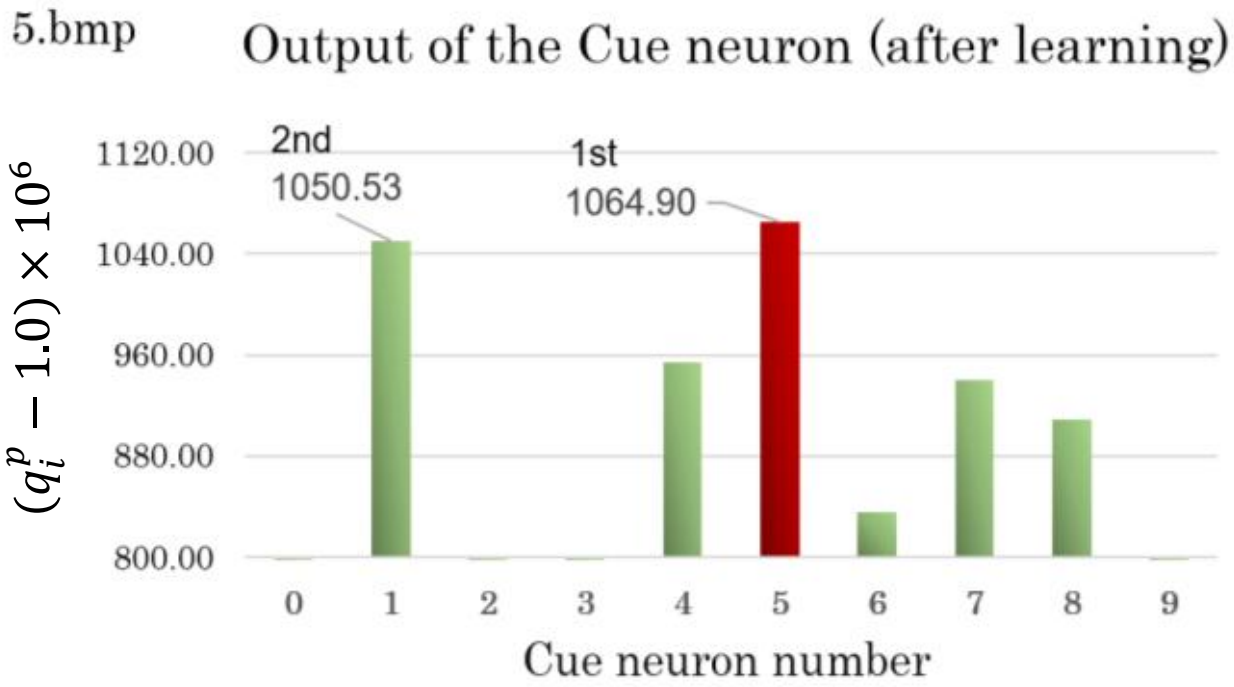

6.bmp

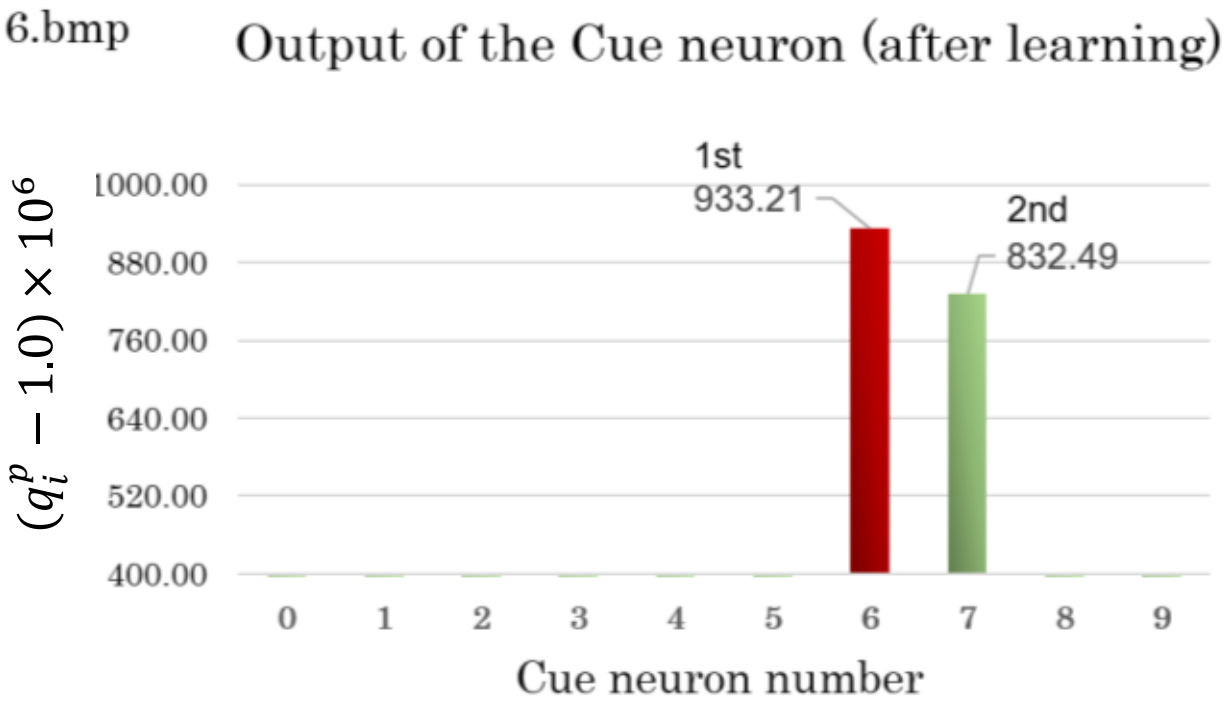

7.bmp

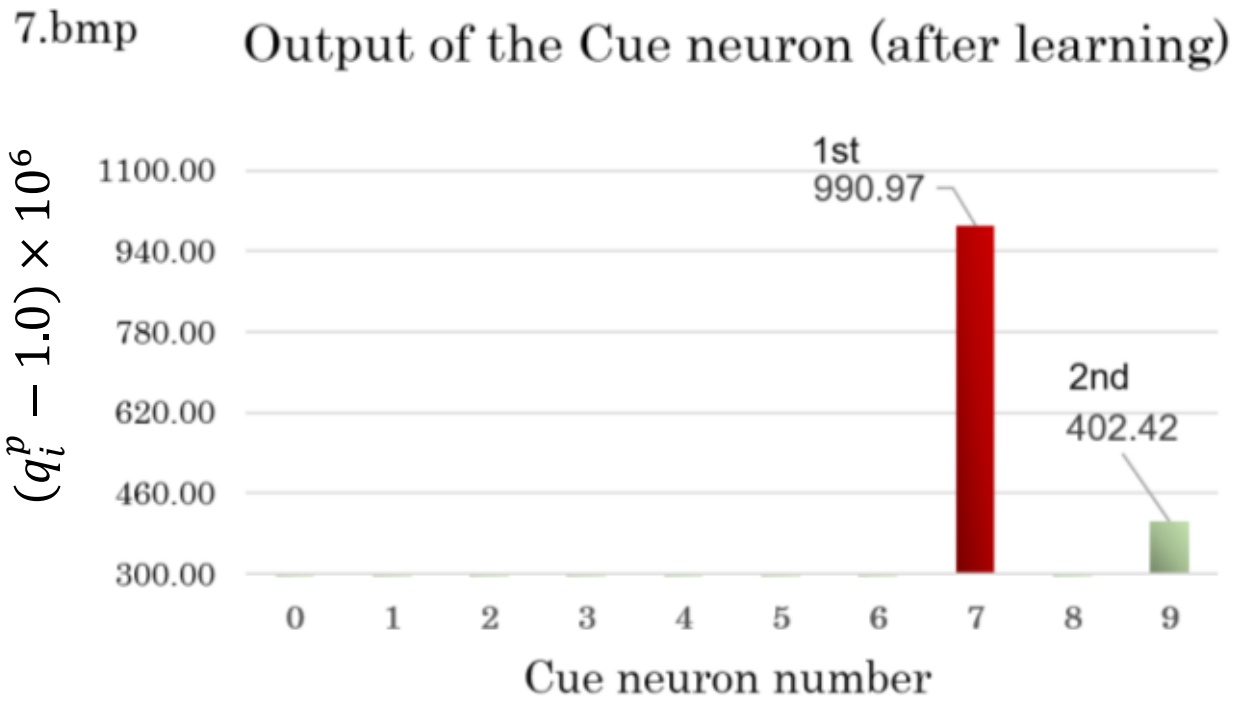

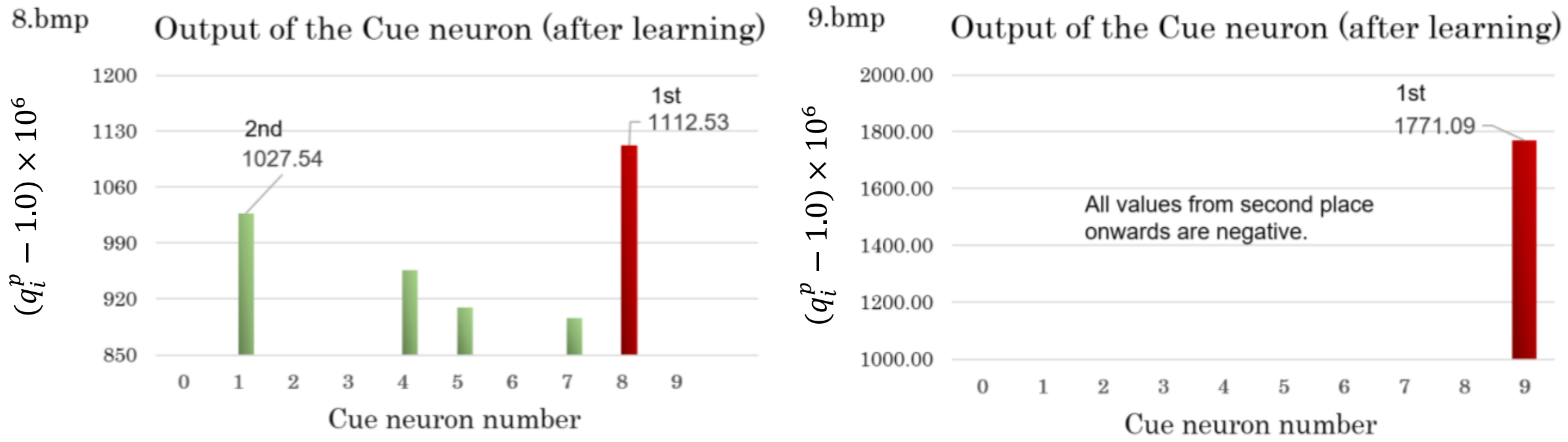

Figure.4: Output values of the Cue neurons when complete images (100% of the original images) with no missing portions are presented to the Recall Net, after learning the connection weights $w_{ji}^p$ and $v_{ij}^p$. The vertical axis represents the output values $q_j^p$, transformed as $(q_i^p - 1.0) \times 10^6$, and the horizontal axis represents the Cue neuron numbers. Note that the BMP file names shown in the upper-left corner of each graph indicate the images presented to the Recall Net. The solid, reddish-brown bar graphs correspond to Cue neurons associated with successful recall. With the exception of 4.bmp, the $q_j^p$ value reached its maximum in all cue neurons involved in the learning process. This indicates that correct recall took place. Note that the labels "1st" and "2nd" attached to the bar graphs indicate the rank of the $q_j^p$ output values.
Meanwhile, for the image 4.bmp, the bar graph with the reddish-brown hatched pattern shows the highest $q_j^p$ value, indicating that the image being recalled (1.bmp) differs from the image that was originally learned and stored (4.bmp), which is a false recall. In this case, the incorrectly recalled image (1.bmp) exhibits the highest $q_j^p$ value. Note that if the recall attempt has failed, the graph background appears in a light yellow color. The difference in the $q_i^p$ value between the image representing an incorrect recall (1.bmp) and the image representing a correct recall (4.bmp) has been $28.24$.

As mentioned above, if the Cue neuron that has learned and stored the presented image responds correctly, the stored image will be recalled accurately. First, Figure.4 shows the firing patterns of the Cue neurons and the corresponding output values $q_i^p$, calculated as $(q_i^p - 1.0) \times 10^6$, when complete images (100% of the original images) with no missing portions are presented to the Recall Net. Note that the graph in Figure.4 was also present in our previous paper [1]. Figure 4 shows the output values $q_j^p$ of the cue neurons (after the learning of $w_{ji}^p$ and $v_{ij}^p$) when a complete image, with no missing parts (100% of the original image), is provided as input. The vertical axis represents the output values $q_j^p$, transformed as $(q_i^p - 1.0) \times 10^6$, and the horizontal axis represents the Cue neuron numbers. Note that the Cue neuron numbers correspond the numbers of the memorized images, and the BMP file names shown in the upper-left corner of each graph indicate the images presented to the Recall Net. The solid, reddish-brown bar graphs correspond to Cue neurons associated with successful recall. With the exception of 4.bmp, the $q_j^p$ value reached its maximum in all cue neurons involved in the learning process. This indicates that correct recall took place. The labels “1st” and “2nd” above the bars indicate the first and second-highest output values of $q_i^p$, respectively. In Figure.4, a light-yellow background indicates an incorrect recall. For the image 4.bmp, the bar graph with the reddish-brown hatched pattern shows the highest $q_j^p$ value, indicating that the image being recalled (1.bmp) differs from the image that was originally learned and stored (4.bmp), which is a false recall. In this case, the $q_i^p$ (which ranked second) value for the correct recall 4.bmp and the difference between this and the $q_i^p$ (which ranked first) value for the incorrect recall has been $28.24$. The $q_i^p$ value for 1.bmp is slightly bigger than that for 4.bmp. Although this is a qualitative observation, a comparison of the two images in Appendix A suggests that their sky regions may be similar. To investigate such incorrect recall cases, a quantitative evaluation method is also needed. Regarding this issue, we will examine it below using a missing-region filter. Furthermore, using the image numbers obtained through recall, we reconstructed the images by adding BMP headers to the image data obtained from Equation (1). As a result, all reconstructed images were identical to their corresponding original images.

Next, Figs. 5a–5i show the firing patterns of the Cue neurons and their output values $q_i^p$ when the nine types of incomplete images are presented to the Recall Net. By comprehensively examining the results obtained using all nine types of missing-region filters, we will investigate whether it is possible to eliminate incorrect recalls and arrive at accurate recall determinations. Figure.5a shows the result obtained using an image processed with a 36% missing-region filter (Top Center).

---

Center Top 36% image = CT36%
(Appendix B1)

**Center Top 36% image**

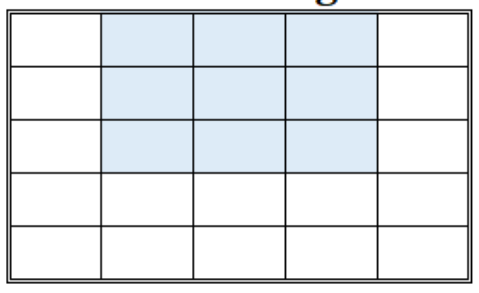

---

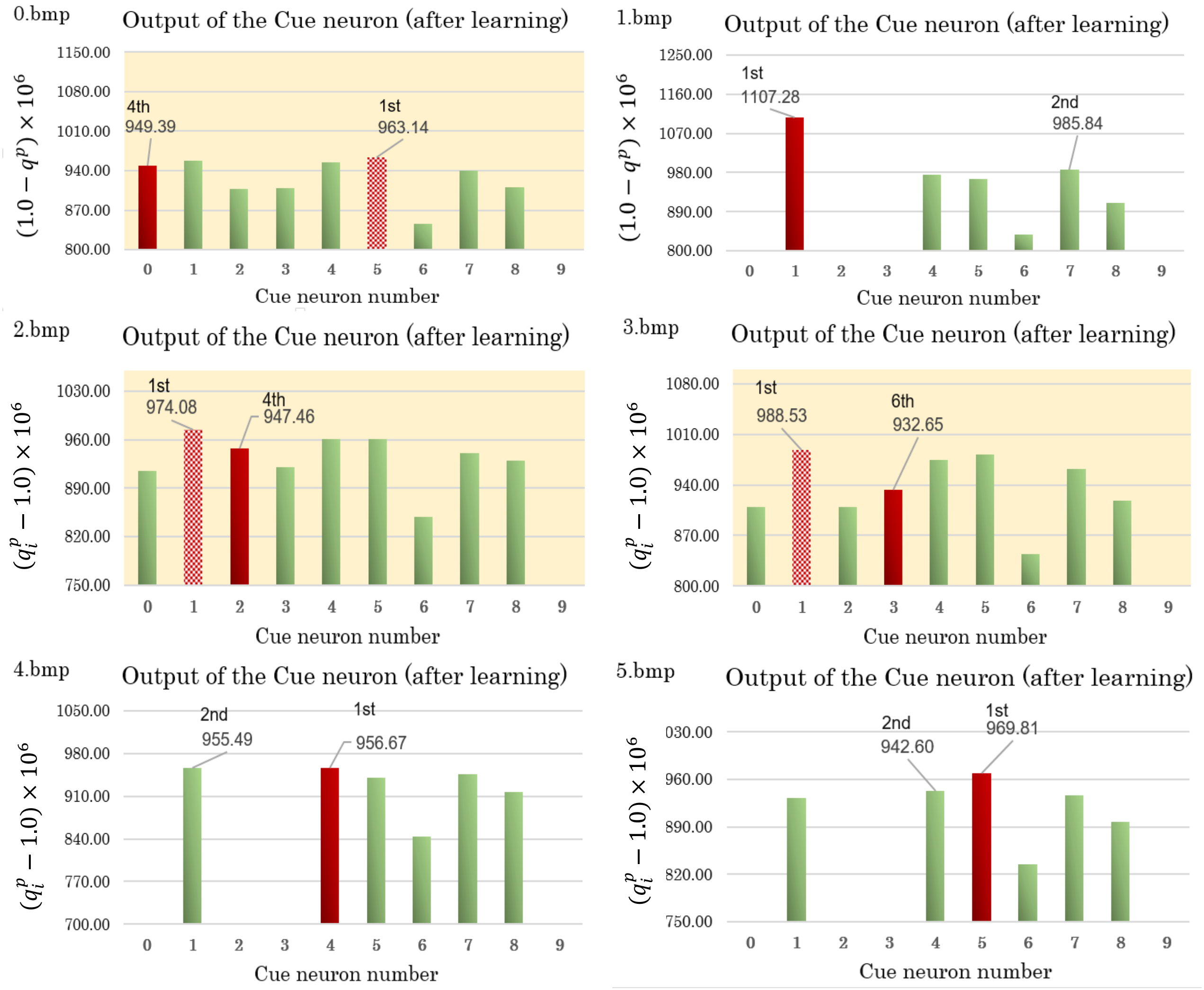

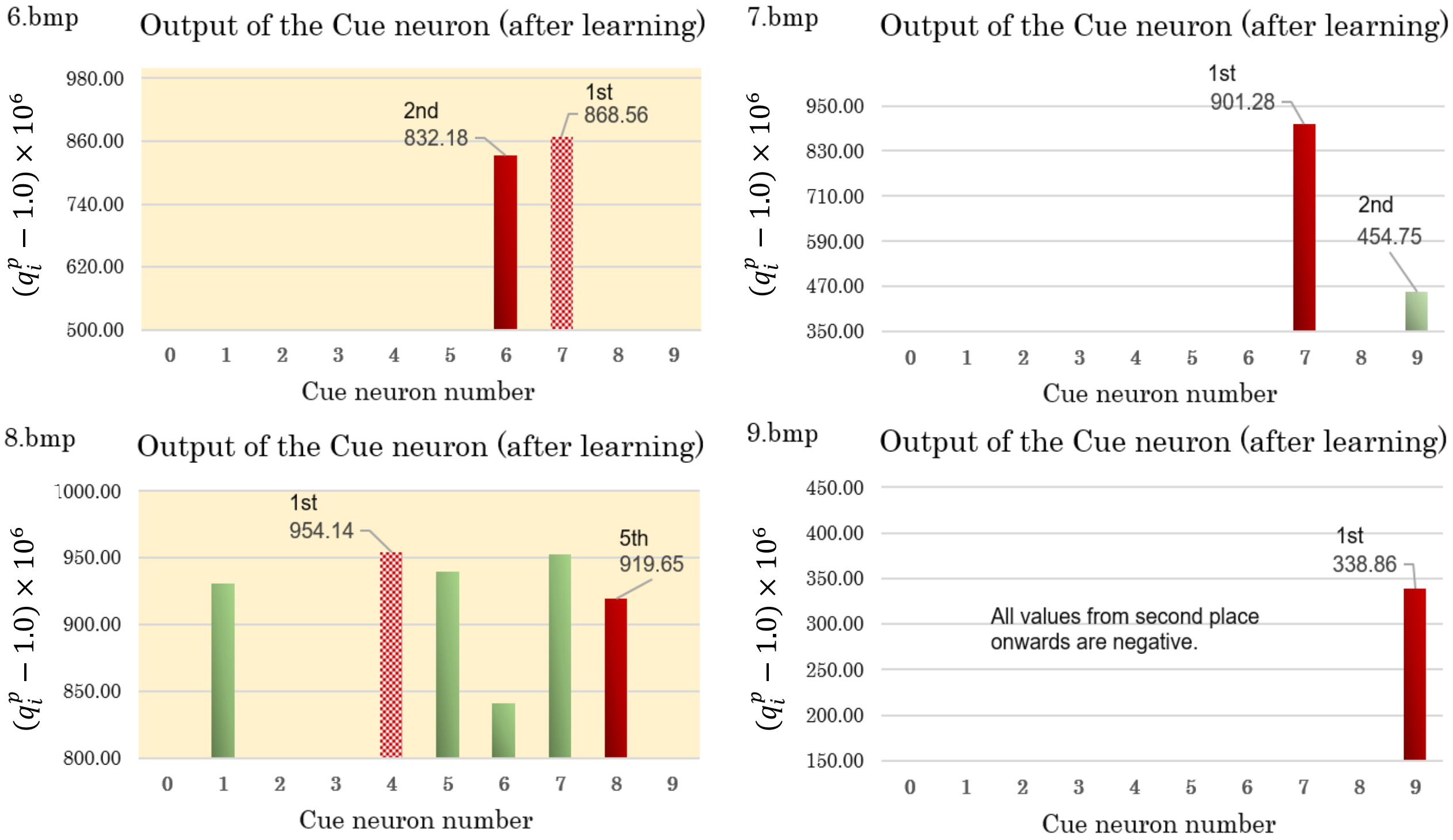

Figure.5a: Image with a 36% missing-region filter applied (Center Top). The meanings of the vertical and horizontal axes are the same as in Figure.4 (and throughout the following figures). For the five images 1.bmp, 4.bmp, 5.bmp, 7.bmp, and 9.bmp, recall has been successful. In contrast, for the five images 0.bmp, 2.bmp, 3.bmp, 6.bmp, and 8.bmp, the result has been a false recall. The largest difference in $q_j^p$ values associated with incorrect recall is 55.88, observed when the presented image is 3.bmp and the incorrectly recalled image is 1.bmp.

---

Center Bottom 36% image = CB36%
(Appendix B2)

**Center Bottom 36% image**

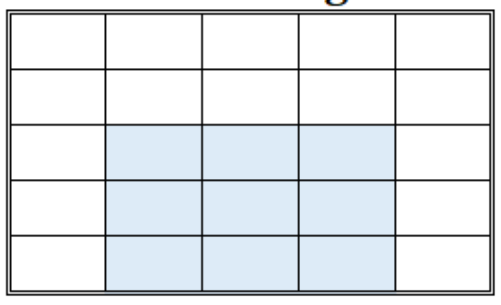

---

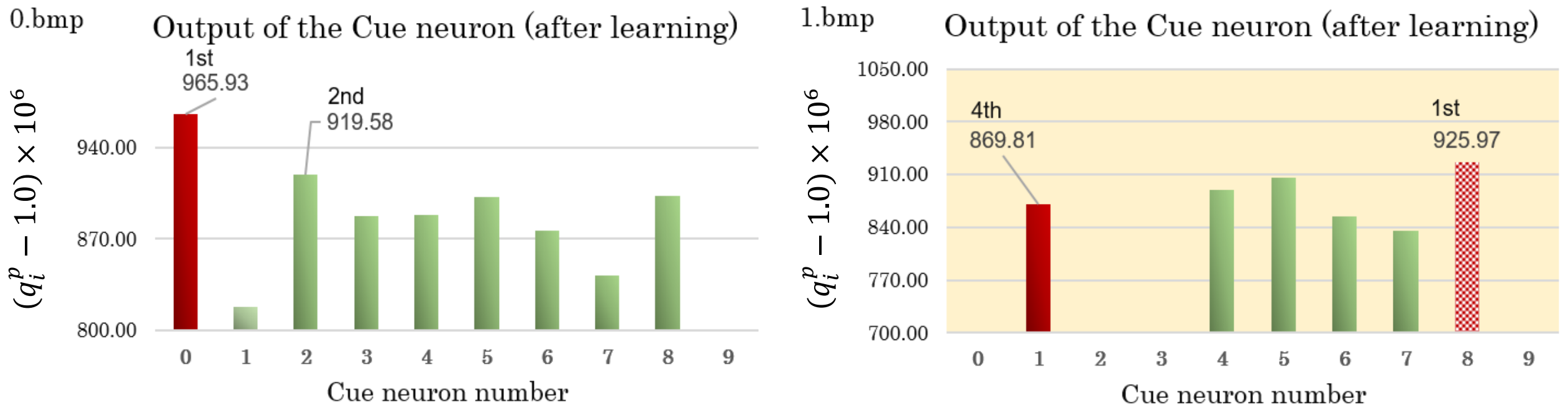

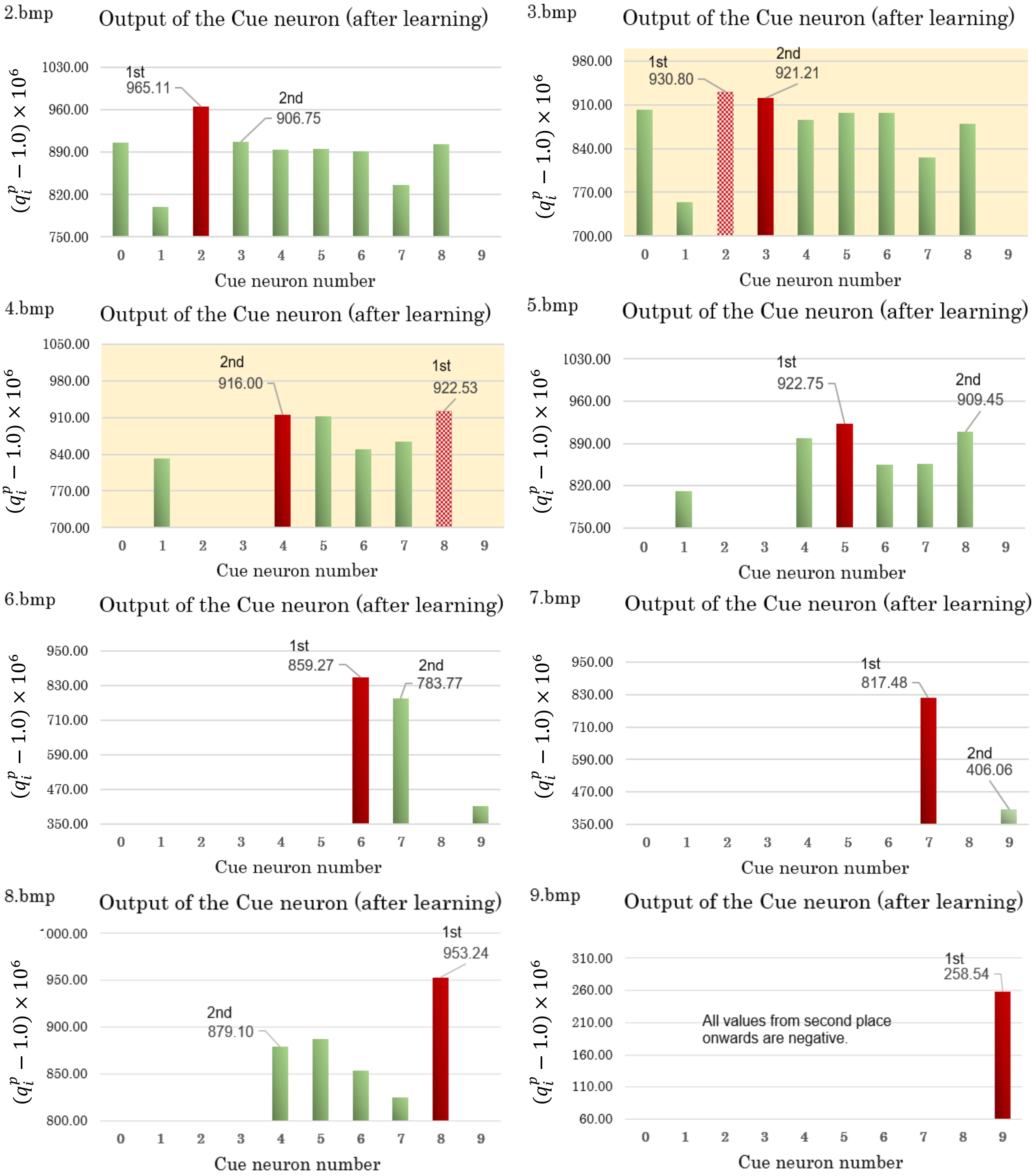

Figure.5b: Image with a 36% missing-region filter applied (Center Bottom). For the seven images 0.bmp, 2.bmp, 6.bmp, 7.bmp, 8.bmp, and 9.bmp, recall has been successful. In contrast, for the three images 1.bmp, 3.bmp, and 4.bmp, the result has been a false recall. The largest difference in $q_j^p$ values associated with incorrect recall is 56.16, observed when the presented image is 1.bmp and the incorrectly recalled image is 8.bmp.

---

Center Left 36% image = CL36%
(Appendix B3)

**Center Left 36% image**

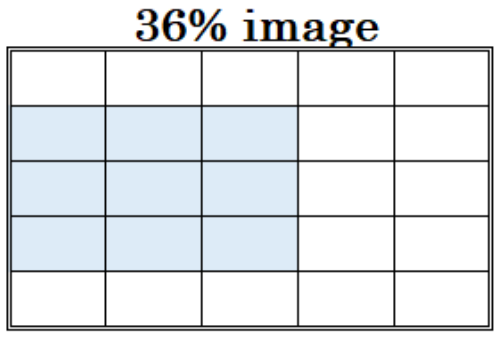

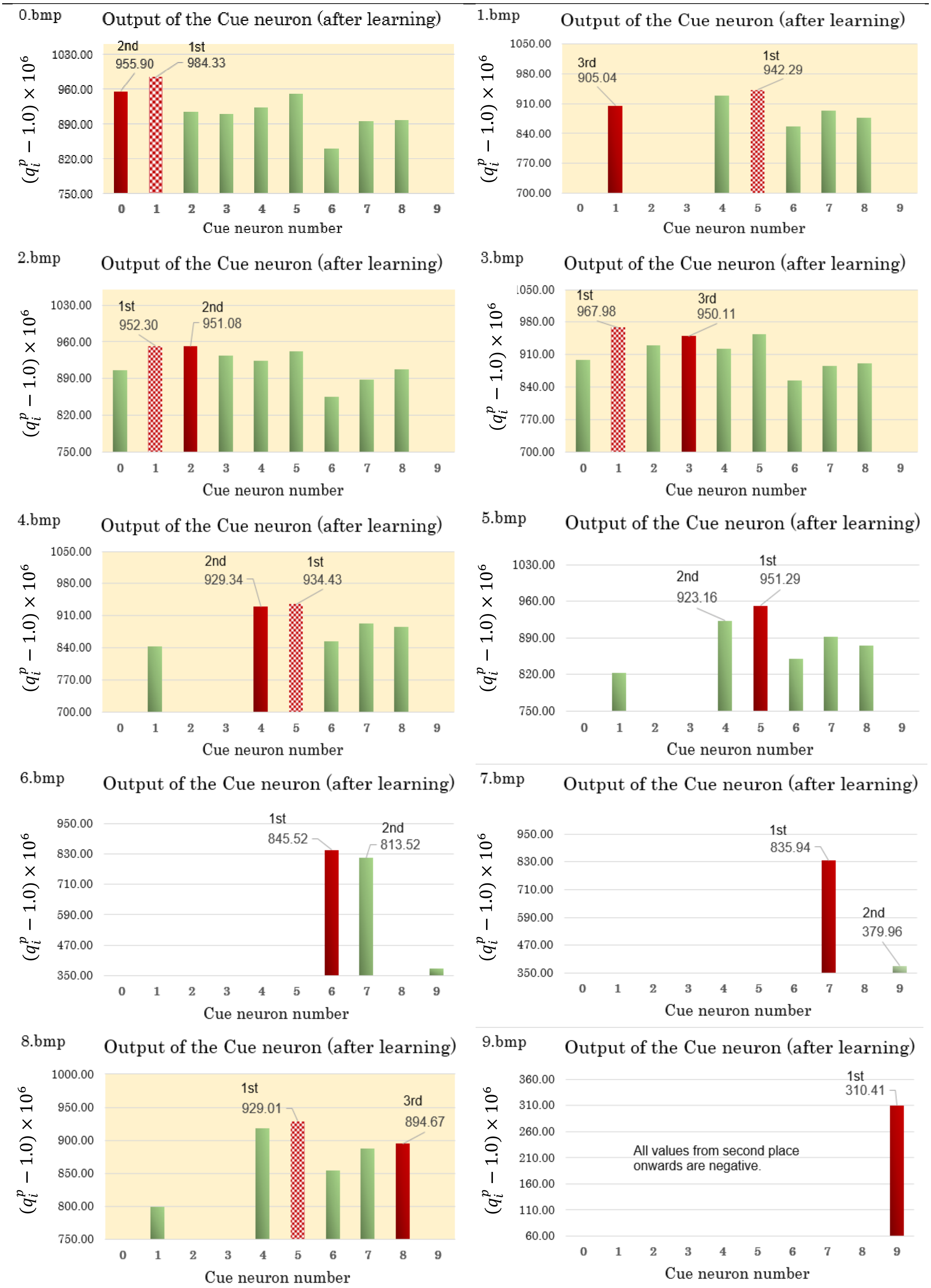

Figure.5c: Image with a 36% missing-region filter applied (Center Left). For the four images 5.bmp, 6.bmp, 7.bmp, and 9.bmp, recall has been successful. In contrast, for the three images 1.bmp, 3.bmp, and 4.bmp, the result has been a false recall. The largest difference in $q_j^p$ values associated with incorrect recall is 37.25, observed when the presented image is 1.bmp and the incorrectly recalled image is 5.bmp.

---

Center Right 36% image = CR36%
(Appendix B4)

**Center Right 36% image**

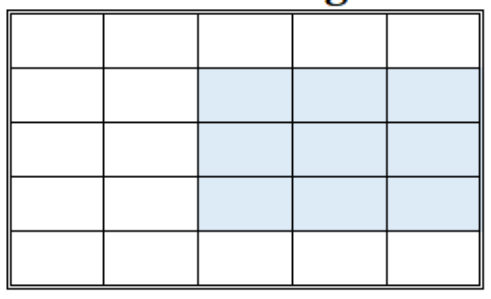

---

0.bmp

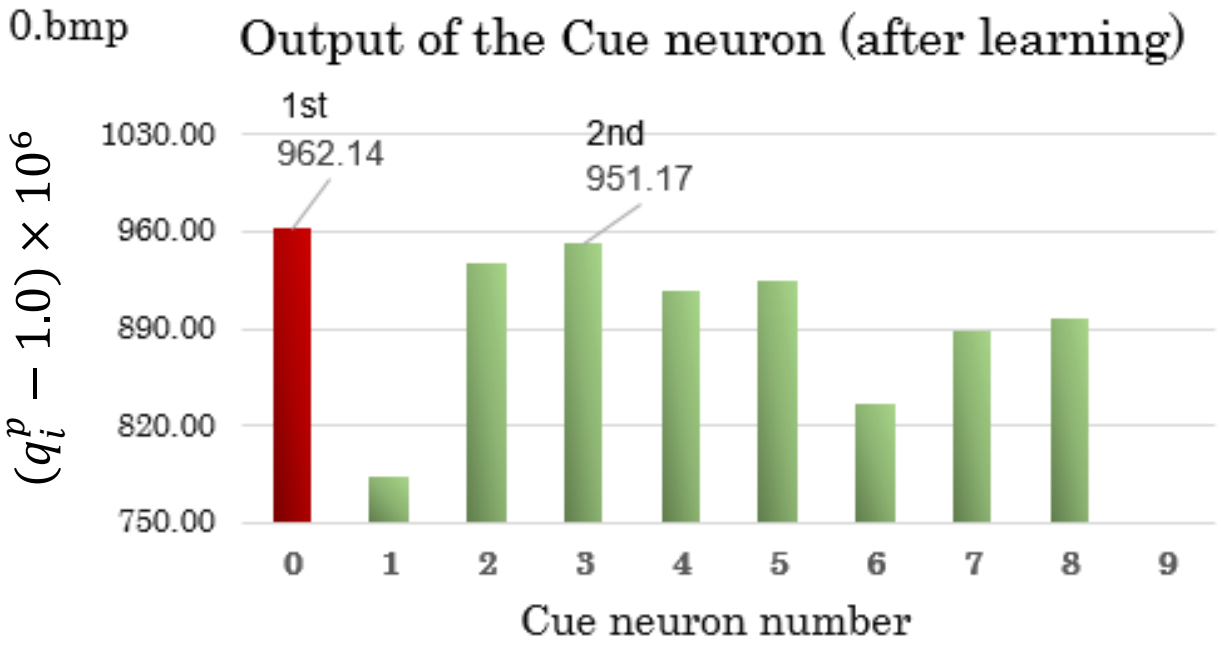

1.bmp

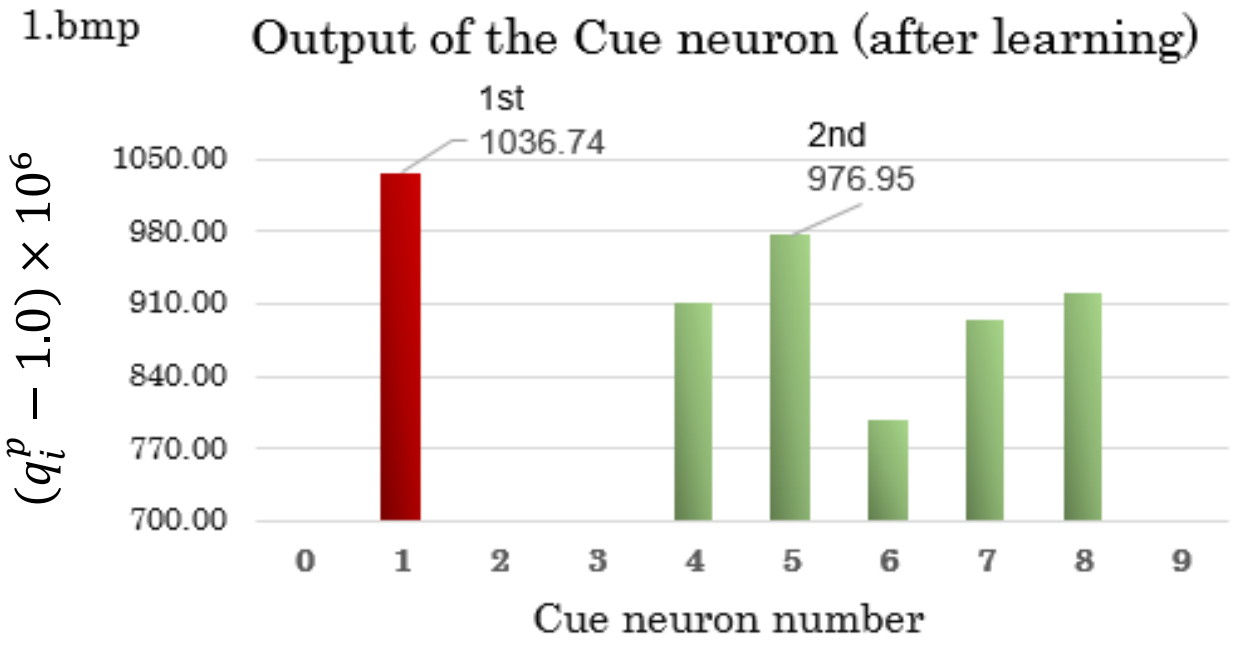

2.bmp

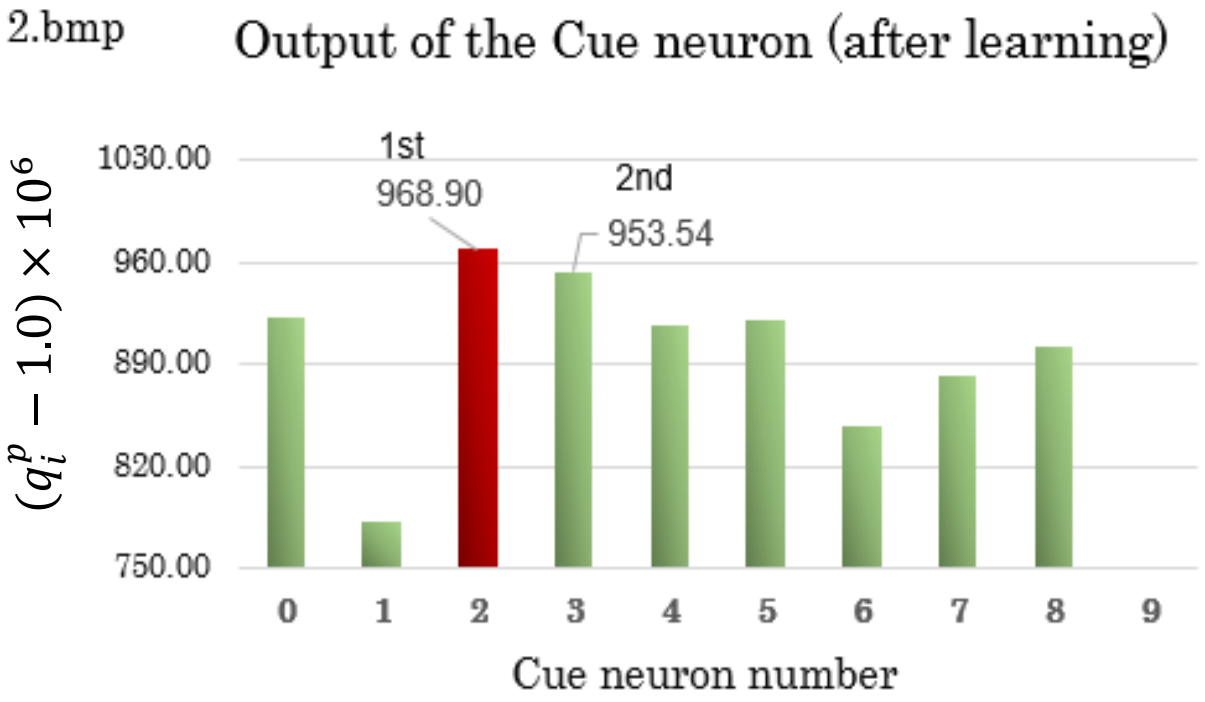

3.bmp

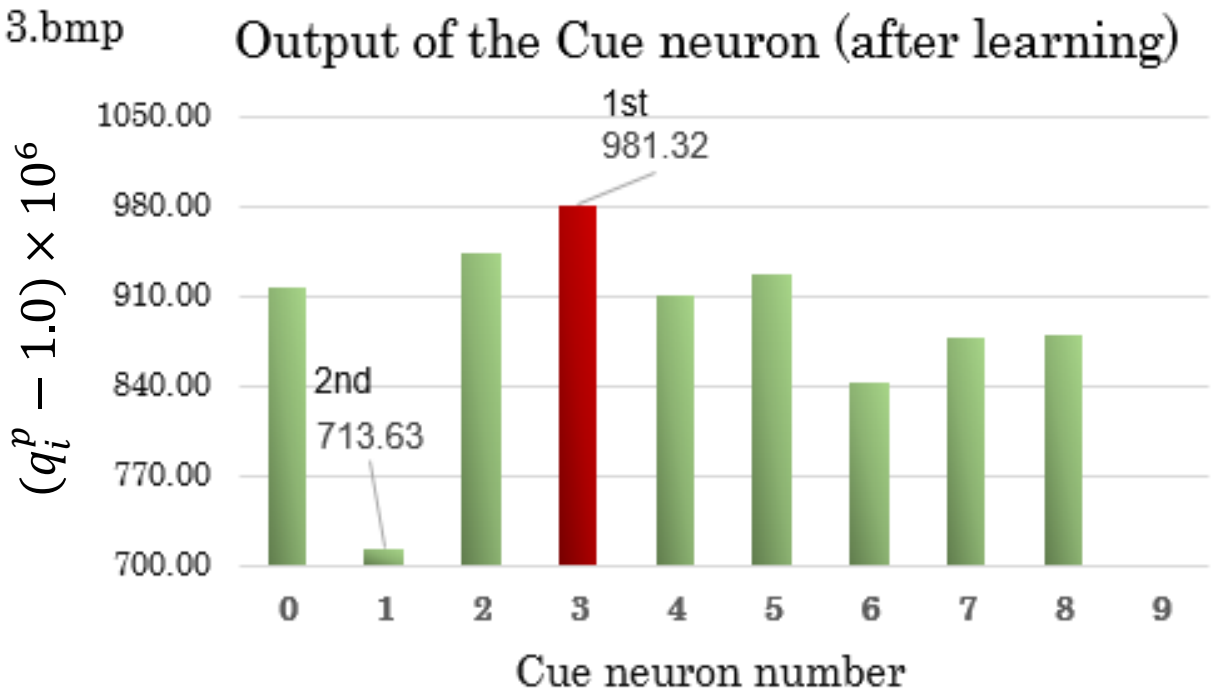

4.bmp

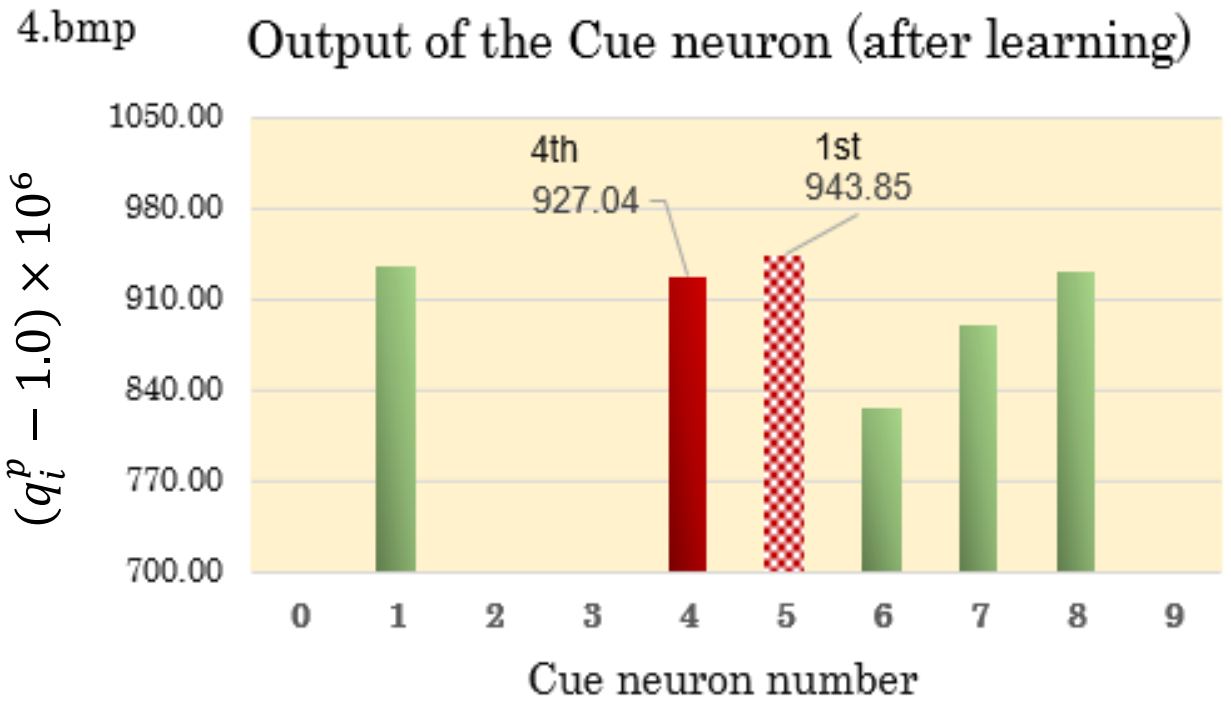

5.bmp

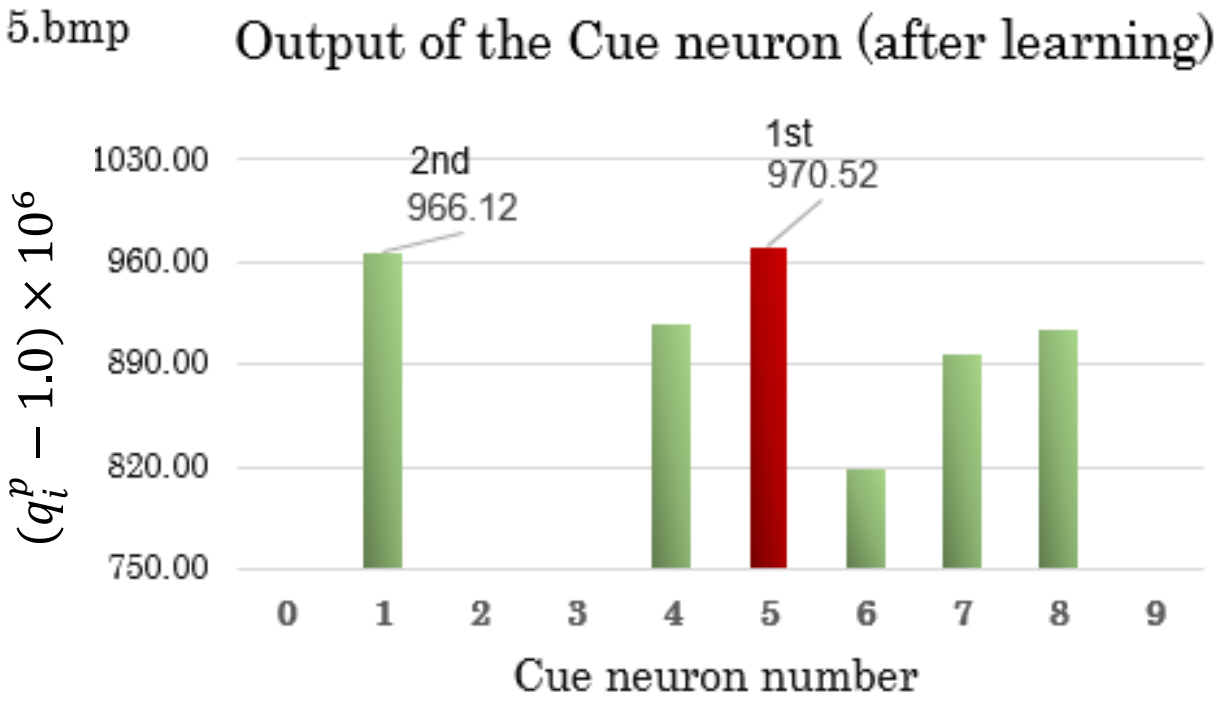

6.bmp

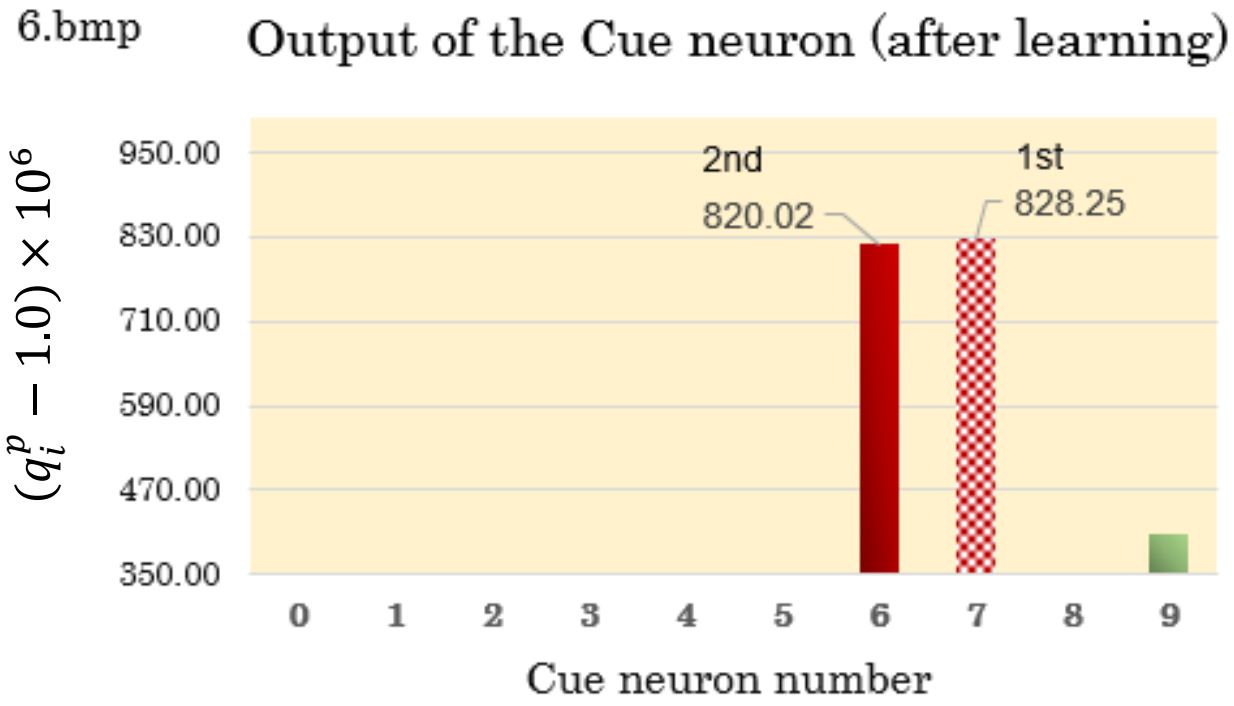

7.bmp

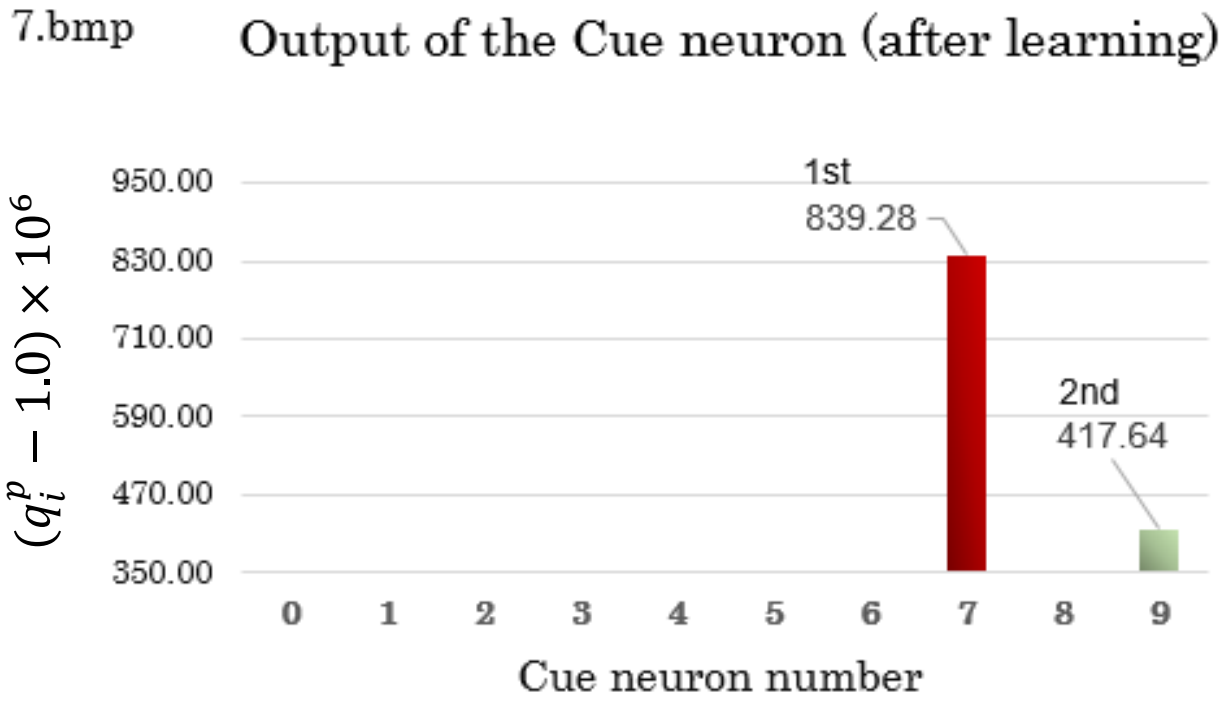

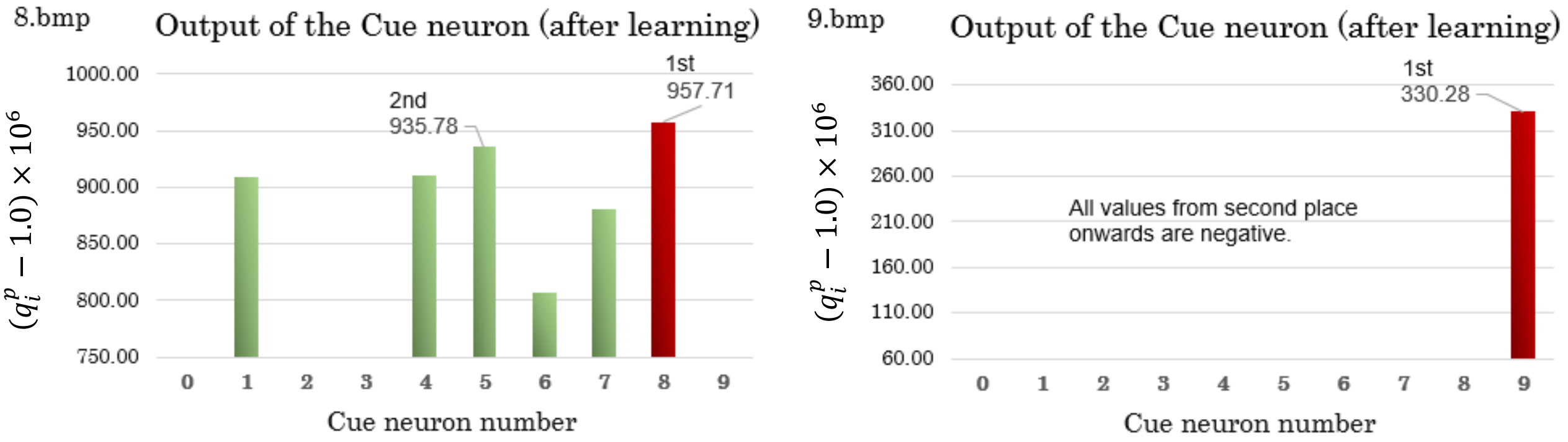

Figure.5d: Image with a 36% missing-region filter applied (Center Right). Recall has been successful for the remaining eight images, excluding 4.bmp and 6.bmp. In contrast, recall has failed for 4.bmp and 6.bmp, resulting in incorrect recall for these two images. The largest difference in $q_j^p$ values associated with incorrect recall is 16.81, observed when the presented image is 6.bmp and the incorrectly recalled image is 7.bmp.

---

Center Center 36% image = CC36%
(Appendix B5)

**Cente Center**
**36% image**

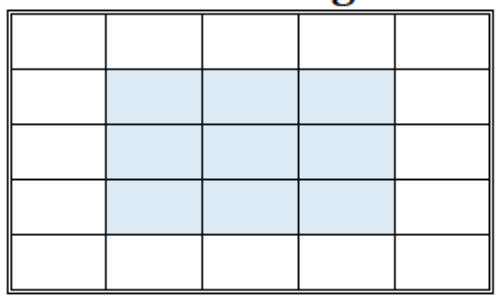

---

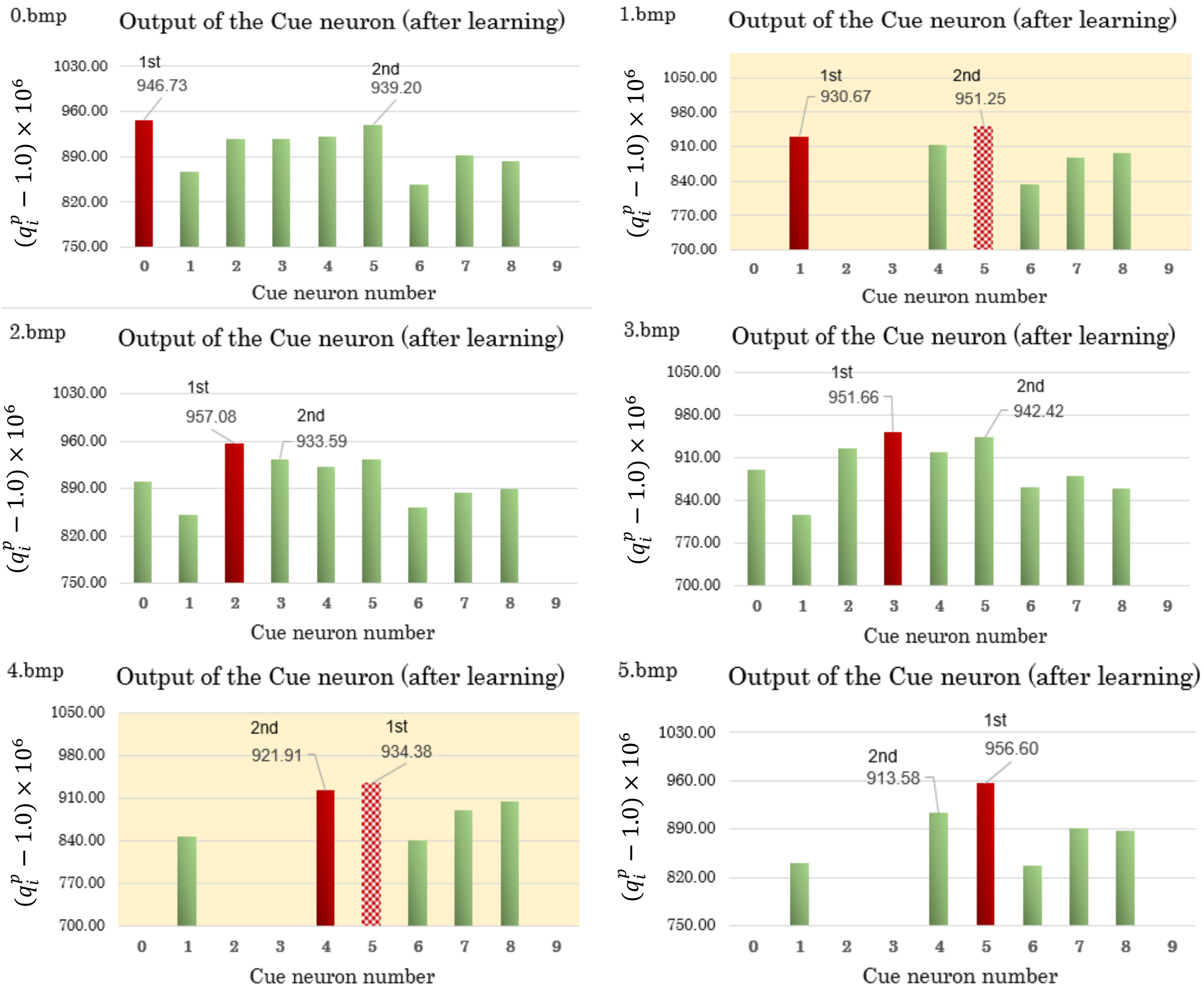

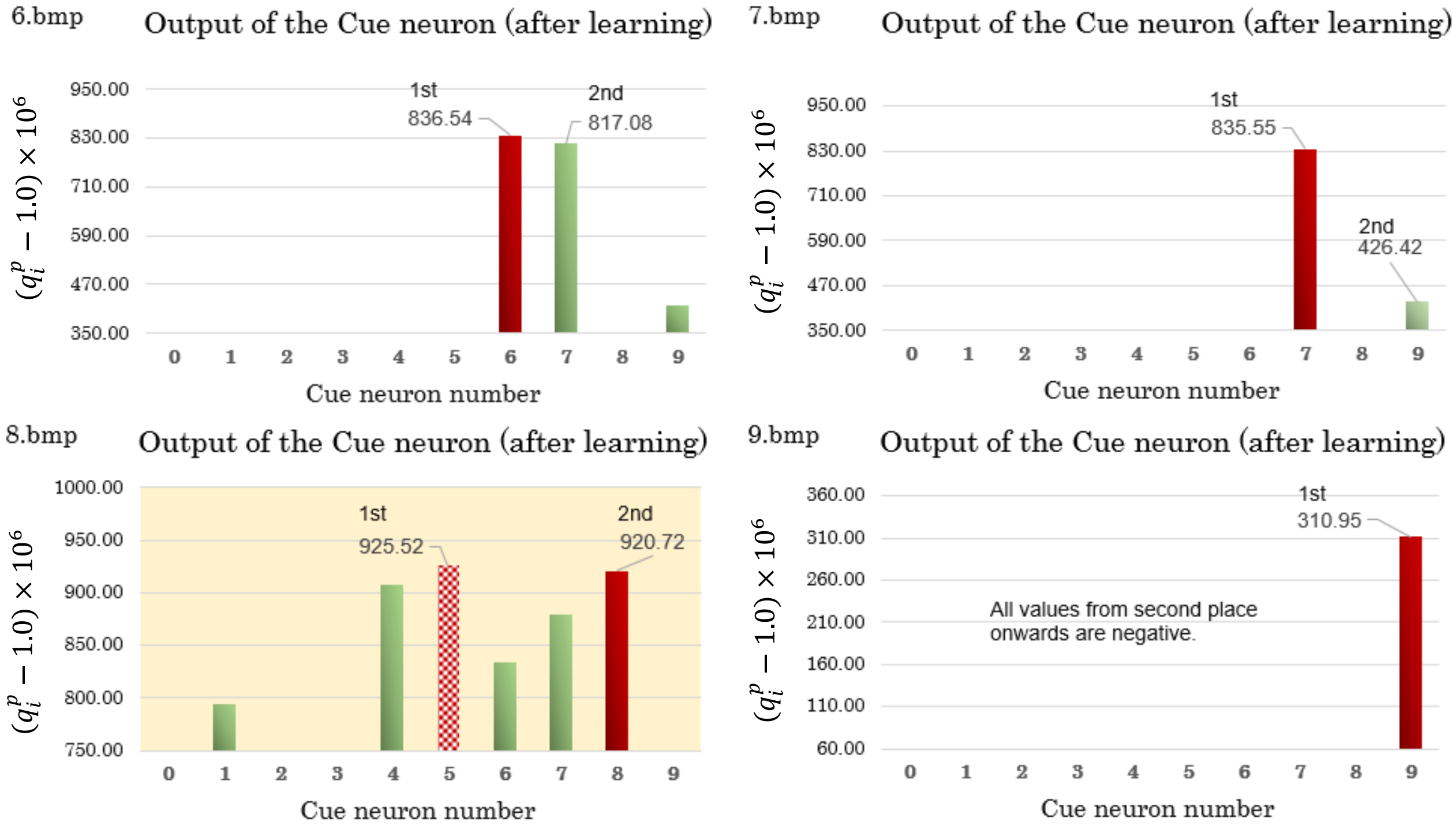

Figure.5e: Image with a 36% missing-region filter applied (Center Center). Recall has been successful for the remaining seven images, excluding 1.bmp, 4.bmp, and 8.bmp. In contrast, recall has failed for 1.bmp, 4.bmp, and 8.bmp, resulting in incorrect recall for these two images. The largest difference in $q_j^p$ values associated with incorrect recall is $20.57$, observed when the presented image is 1.bmp and the incorrectly recalled image is 5.bmp.

---

Top Left 36% image = TL36%
(Appendix B6)

**Top Left**
**36% image**

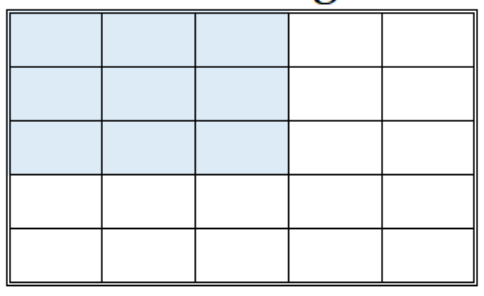

---

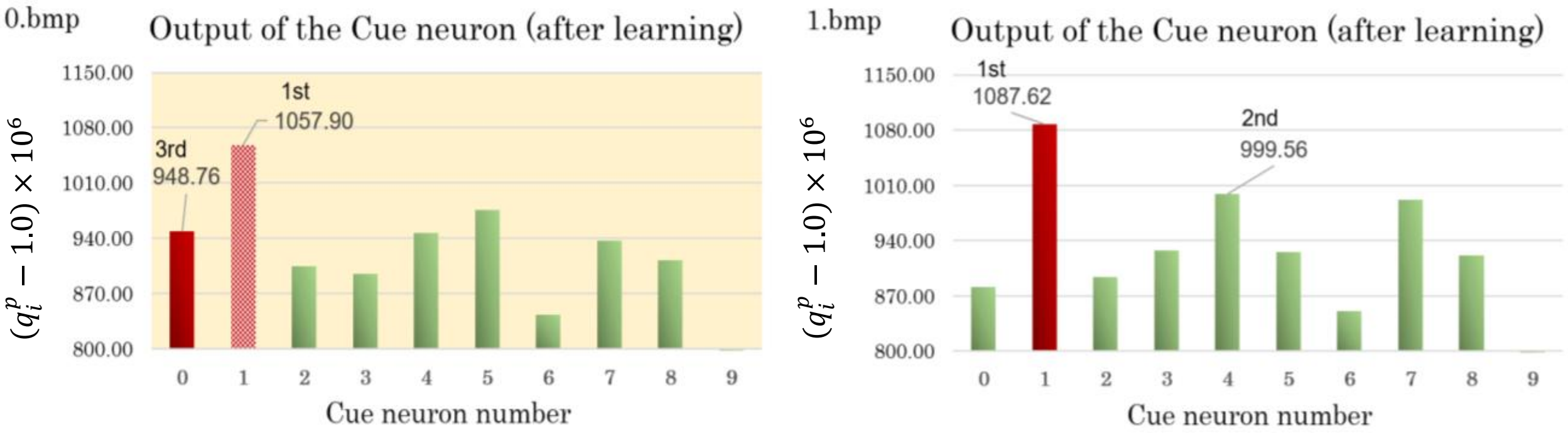

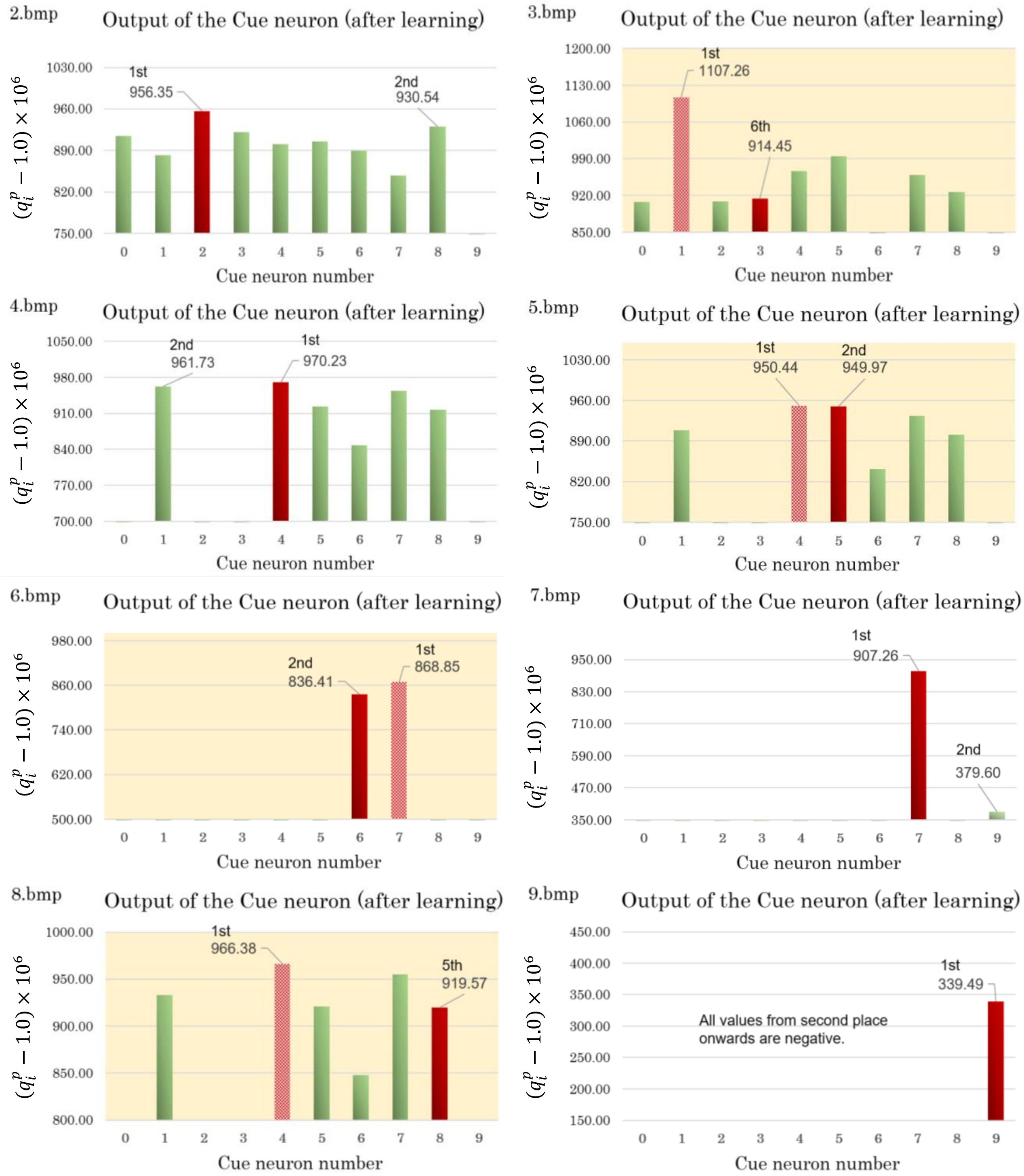

Figure.5f: Image with a 36% missing-region filter applied (Top Left). For the five images 1.bmp, 2.bmp, 4.bmp, 7.bmp, and 9.bmp, recall has been successful. In contrast, for the five images 0.bmp, 3.bmp, 5.bmp, 6.bmp, and 8.bmp, the result has been a false recall. The largest difference in $q_j^p$ values associated with incorrect recall is 192.81, observed when the presented image is 3.bmp and the incorrectly recalled image is 1.bmp.

Top Right 36% image = TR36%
(Appendix B7)

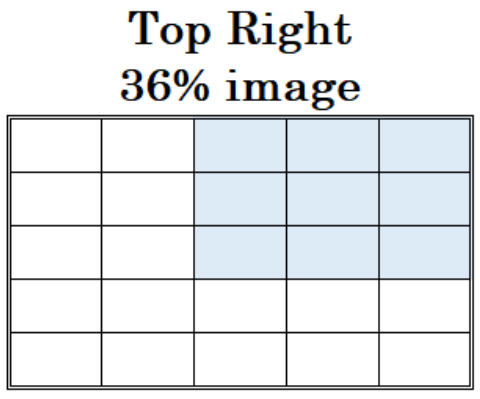

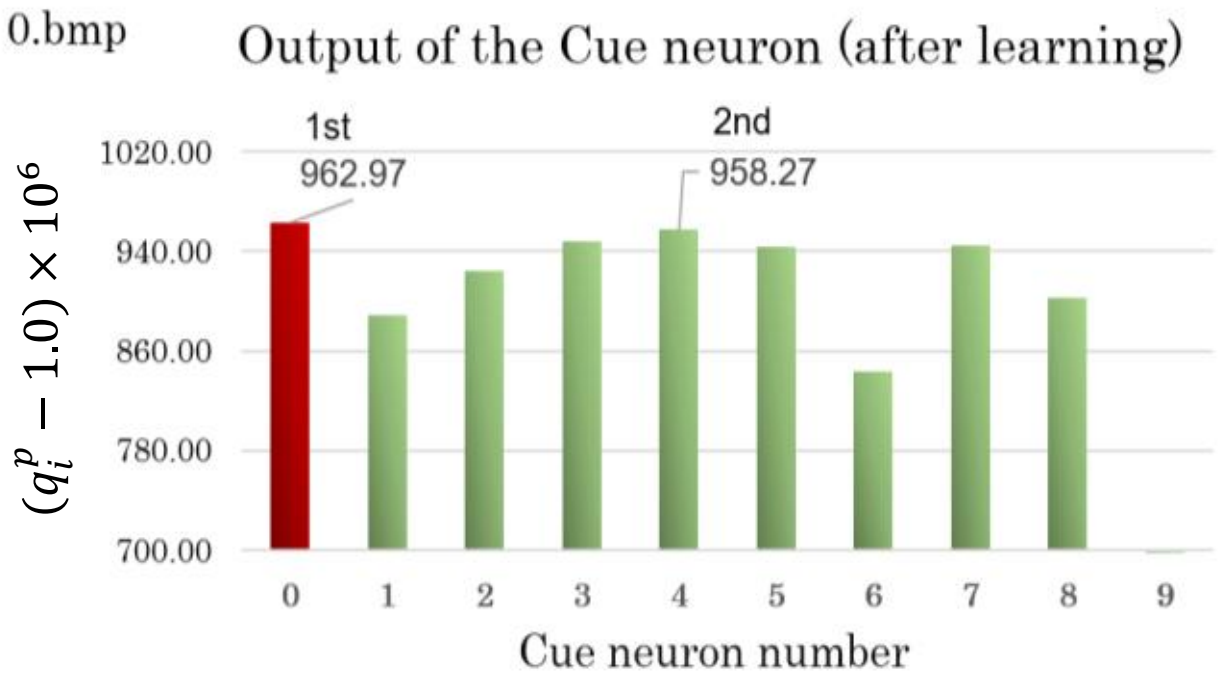

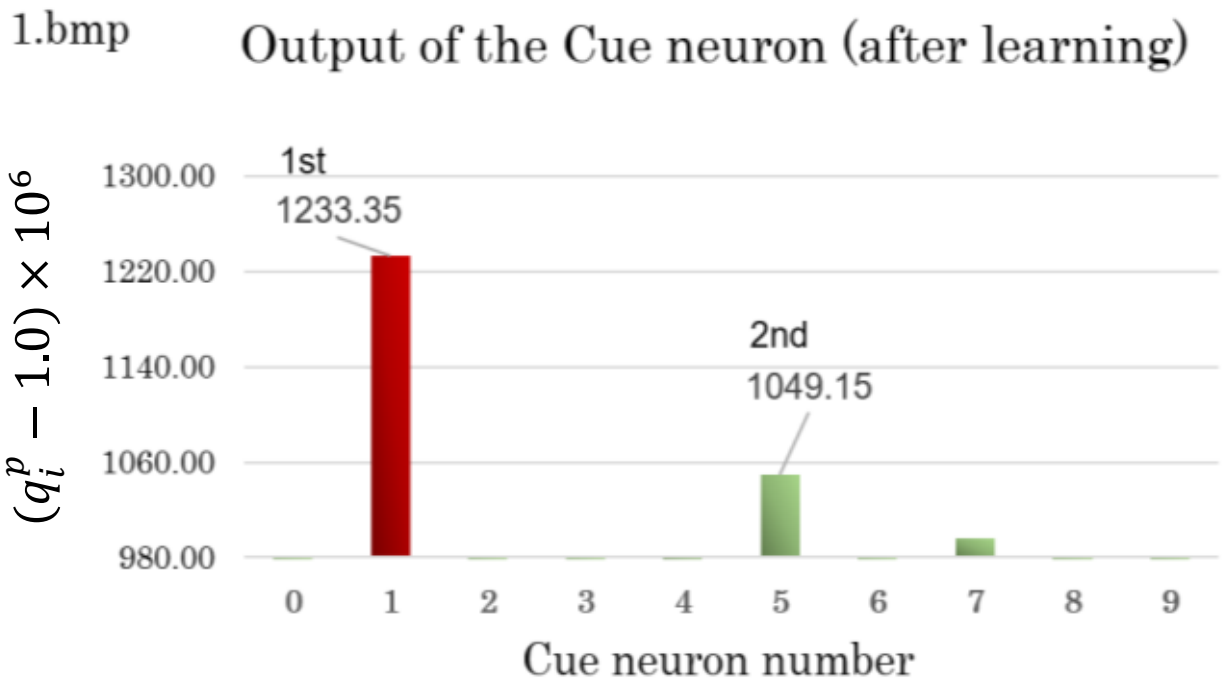

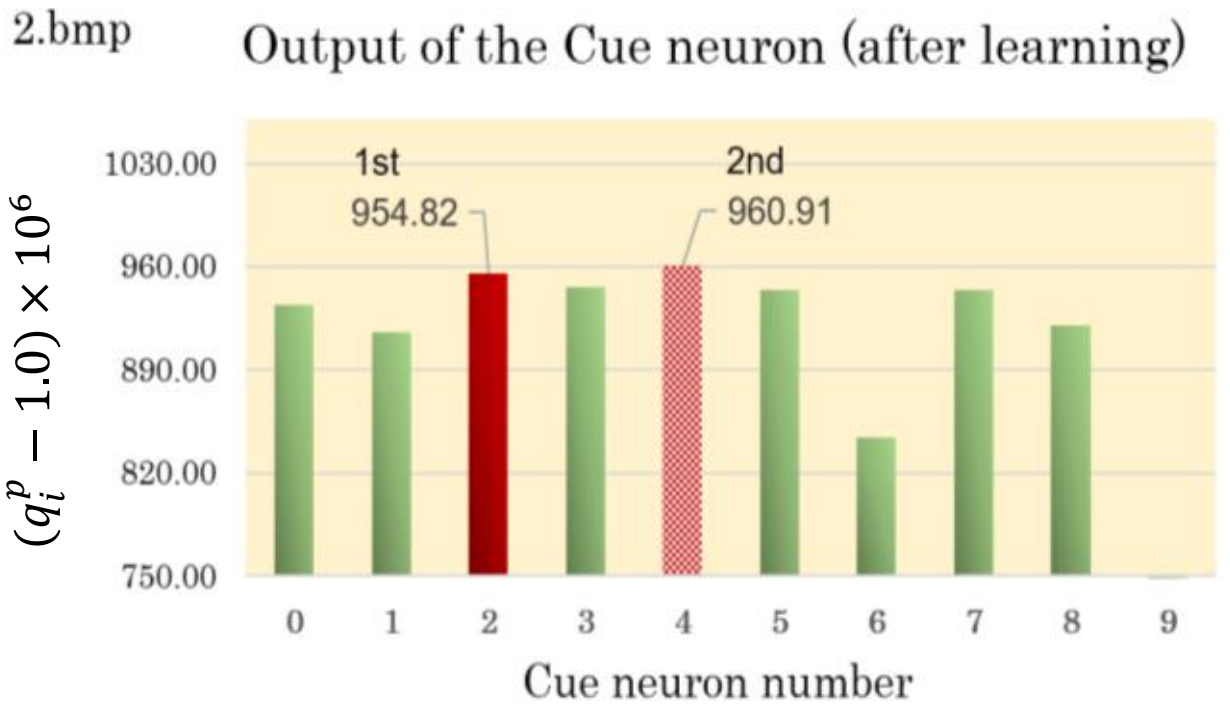

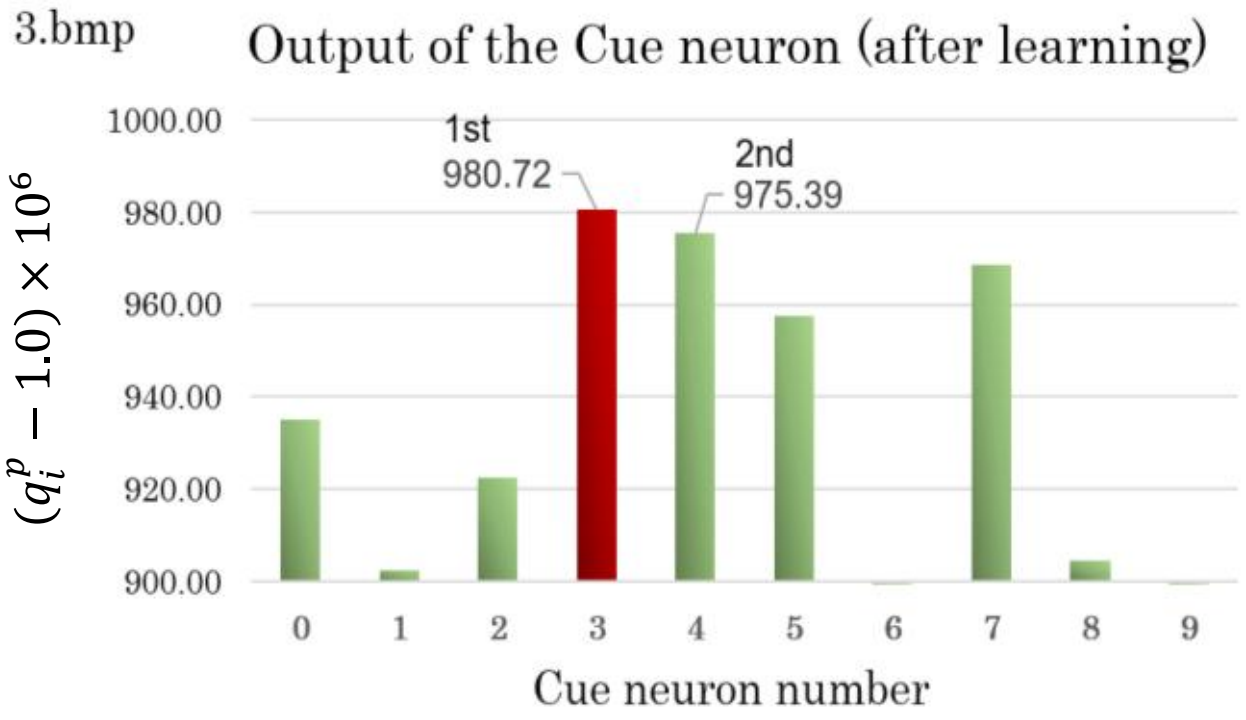

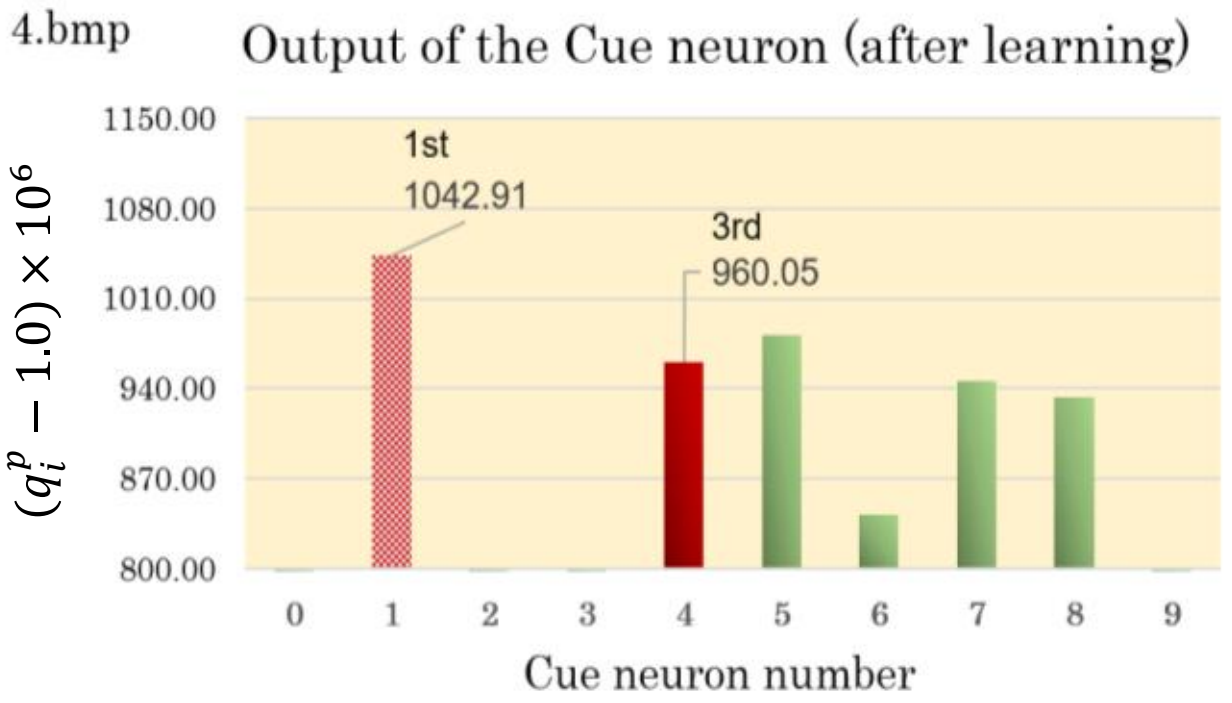

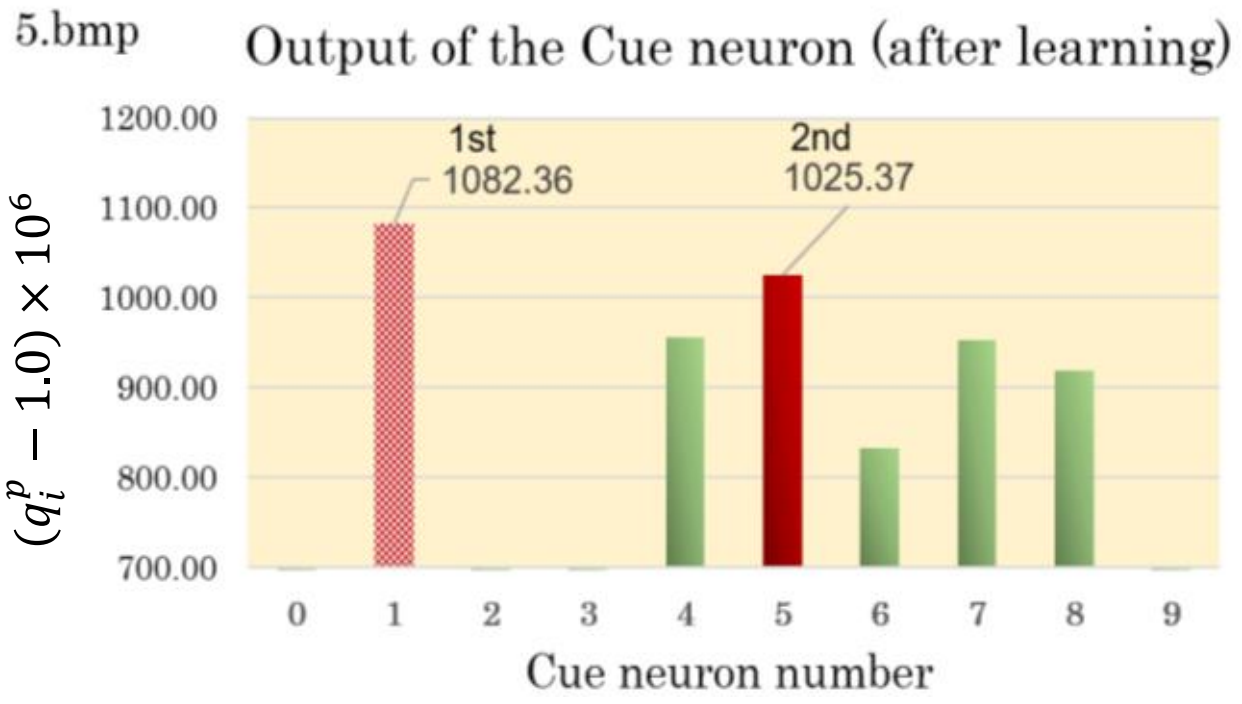

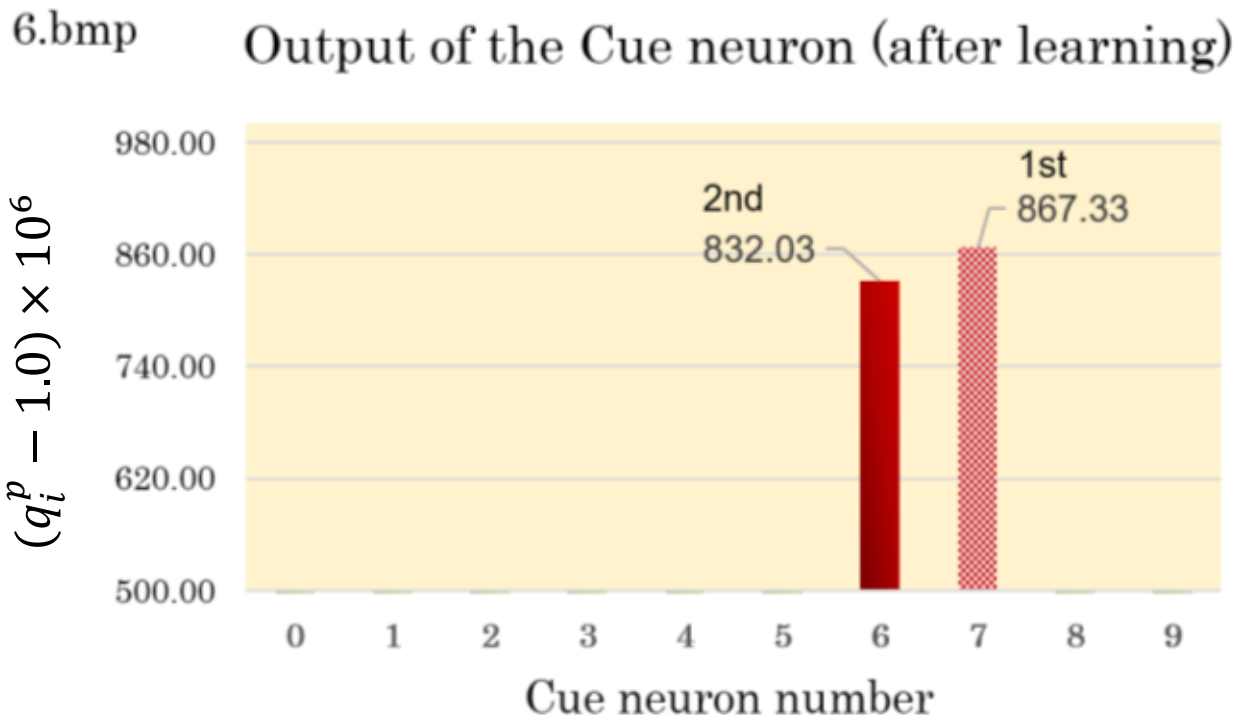

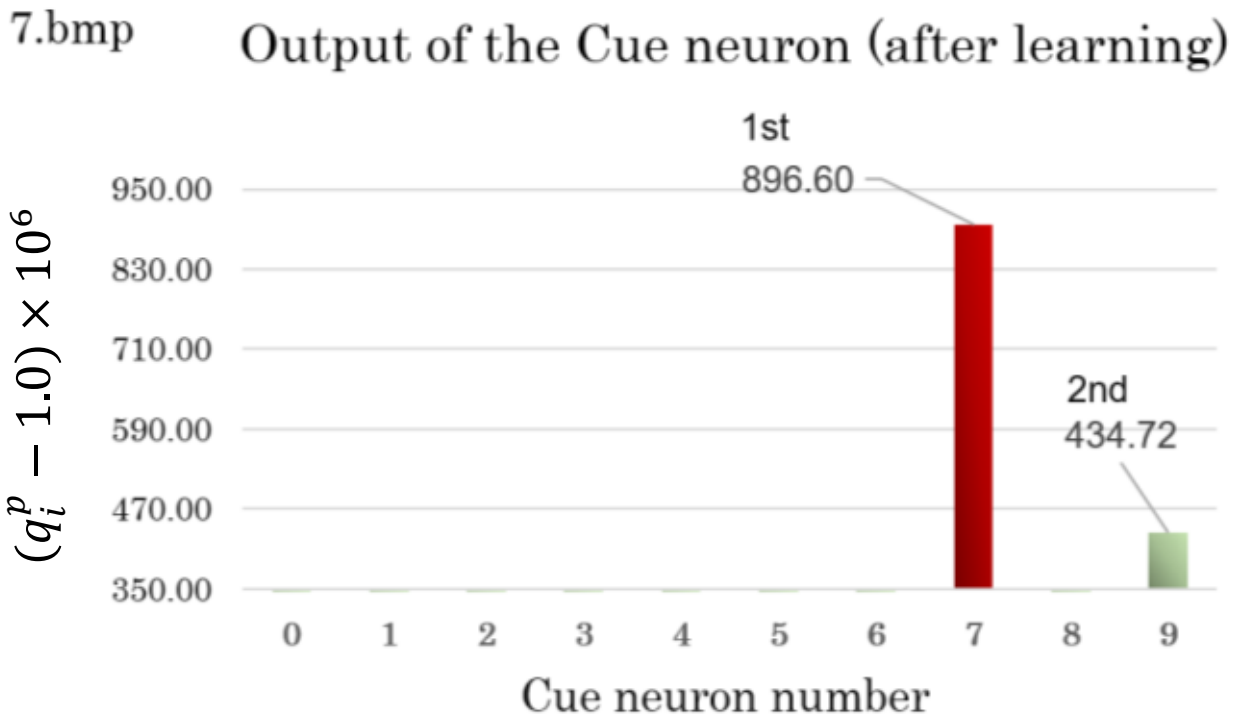

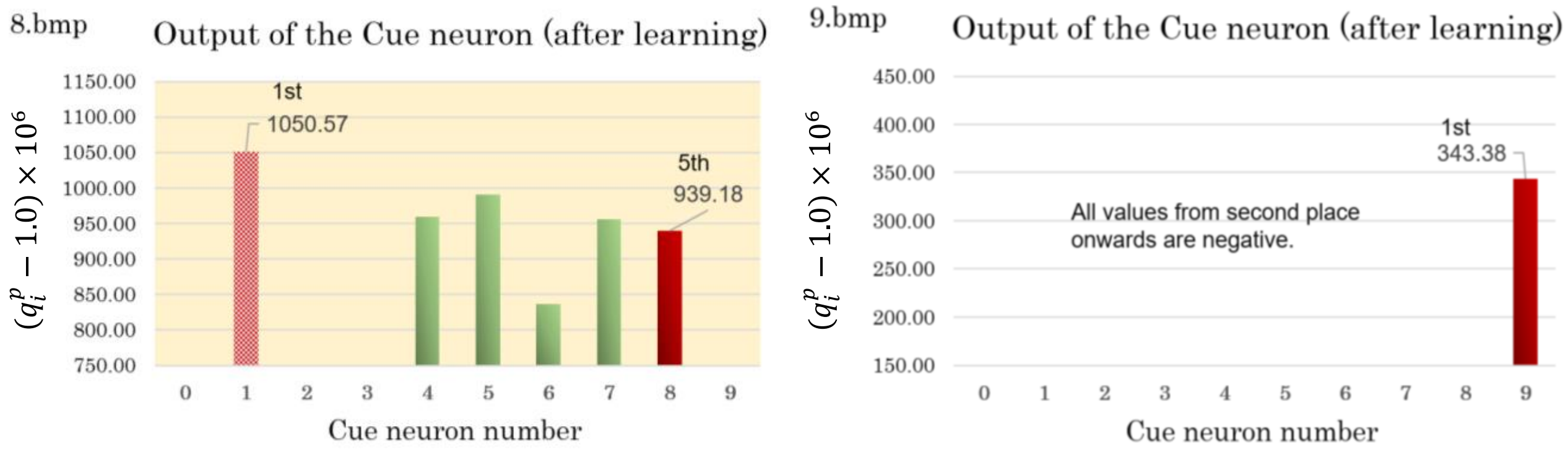

Figure.5g: Image with a 36% missing-region filter applied (Top Right). For the five images 0.bmp, 1.bmp, 3.bmp, 7.bmp, and 9.bmp, recall has been successful. In contrast, for the five images 2.bmp, 4.bmp, 5.bmp, 6.bmp, and 8.bmp, the result has been a false recall. The largest difference in $q_j^p$ values associated with incorrect recall is $111.39$, observed when the presented image is 8.bmp and the incorrectly recalled image is 1.bmp.

---

Bottom Left 36% image = BL36%
(Appendix B8)

**Bottom Left**
**36% image**

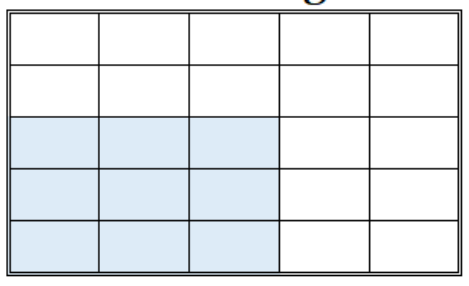

---

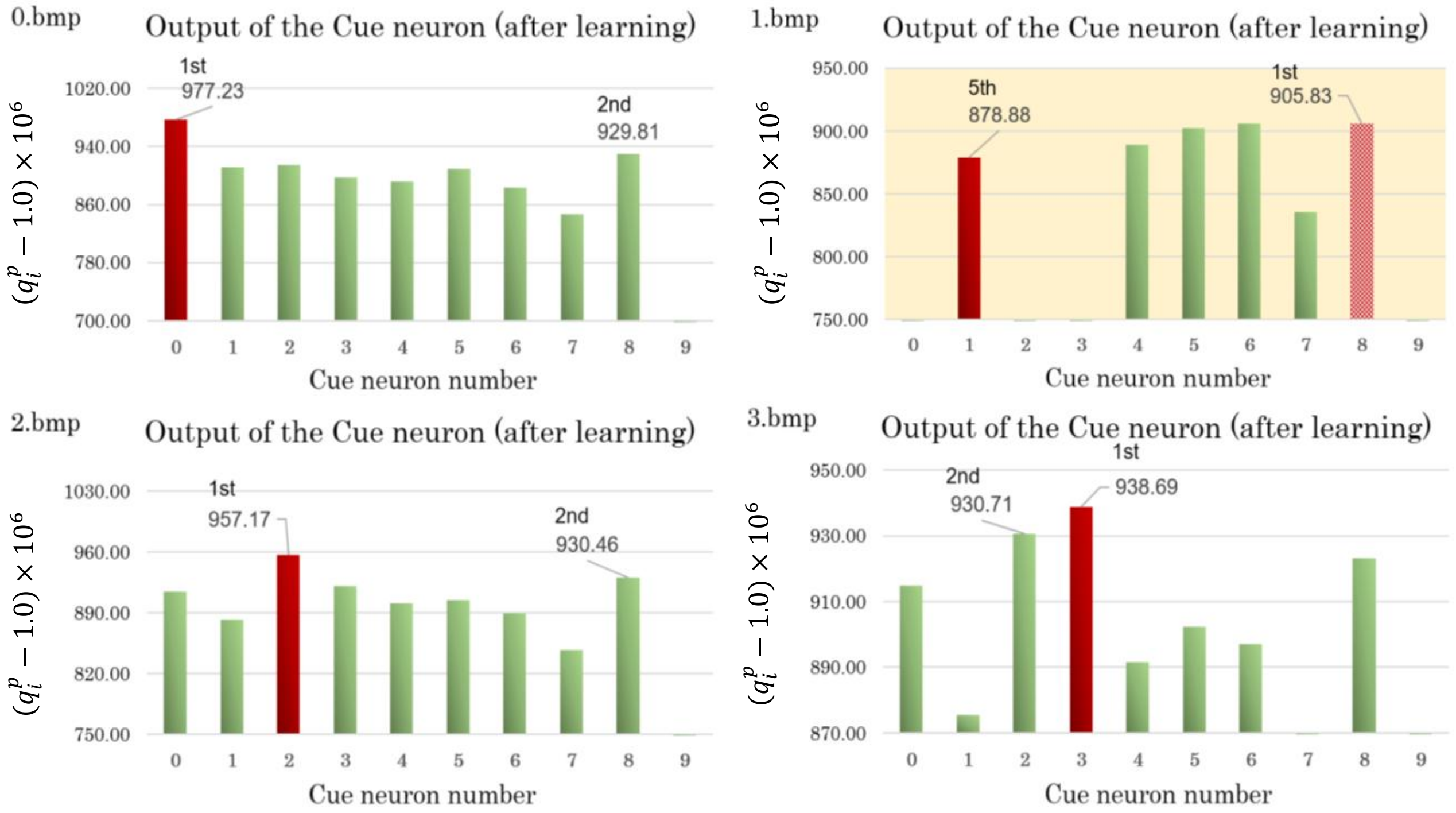

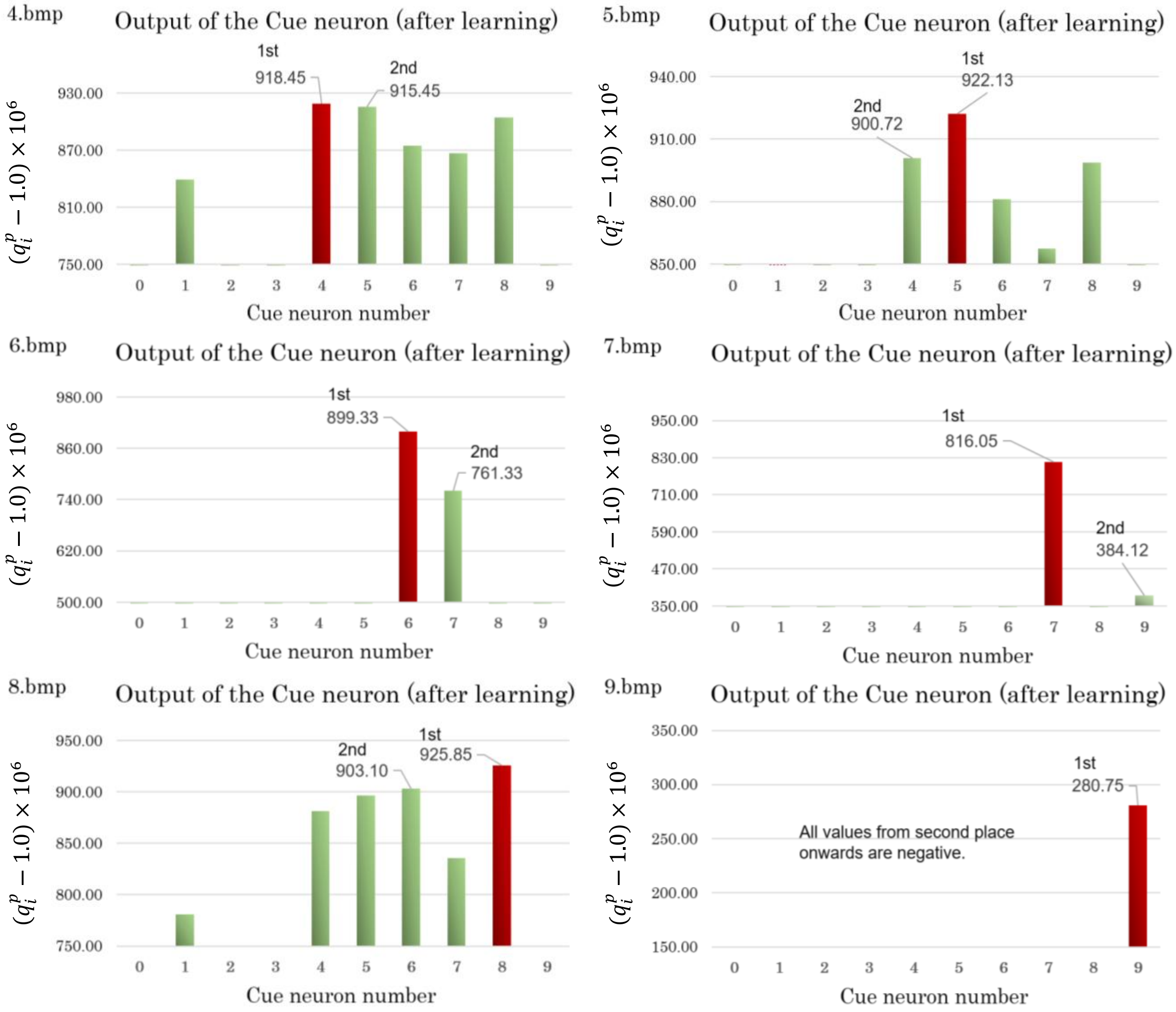

Figure.5h: Image with a 36% missing-region filter applied (Bottom Left). Recall has been successful for the remaining nine images, excluding 1.bmp. In contrast, recall has failed for 1.bmp, resulting in incorrect recall for this image. The largest difference in $q_j^p$ values associated with incorrect recall is 26.96, observed when the presented image is 1.bmp and the incorrectly recalled image is 8.bmp.

---

Bottom Right 36% image = BR36%
(Appendix B9)

**Bottom Right 36% image**

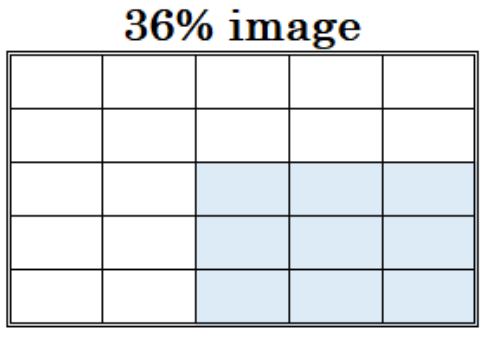

---

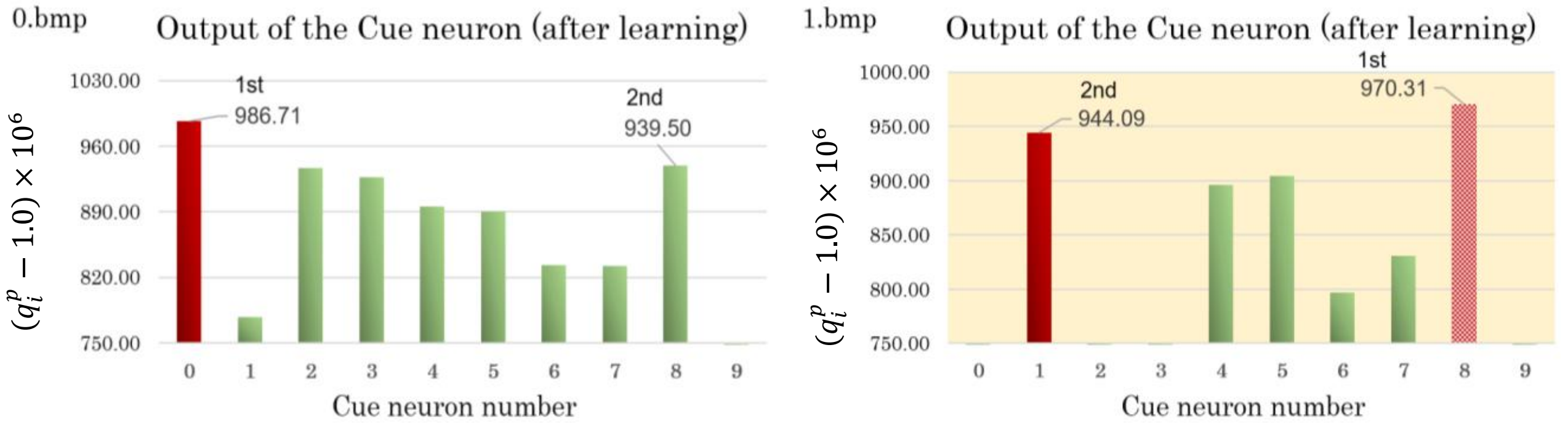

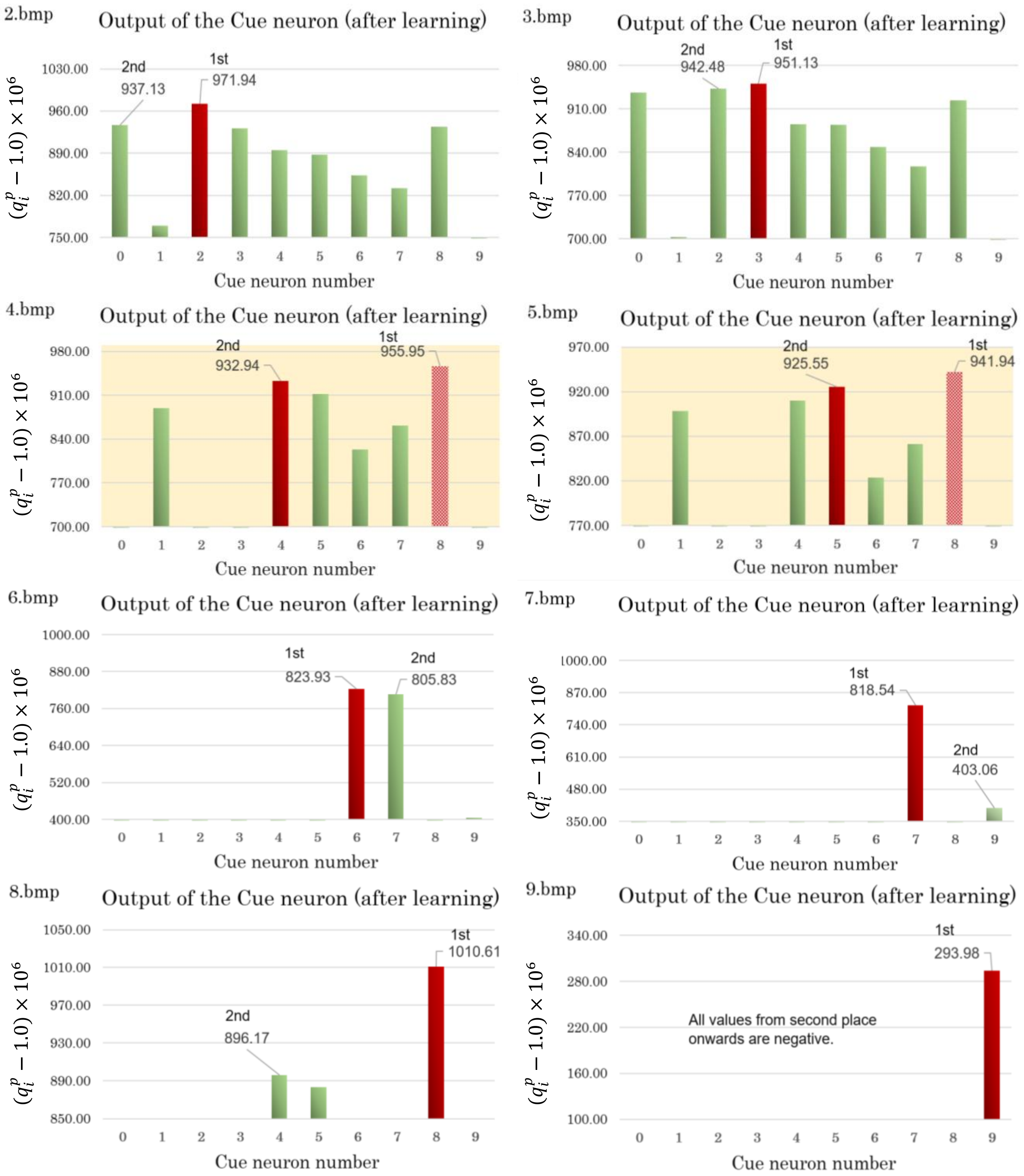

Figure.5i: Image with a 36% missing-region filter applied (Bottom Right). Recall has been successful for the remaining seven images, excluding 1.bmp, 4.bmp, and 5.bmp. In contrast, recall has failed for 1.bmp, 4.bmp, and 5.bmp, resulting in incorrect recall for these three images. The largest difference in $q_j^p$ values associated with incorrect recall is $26.22$, observed when the presented image is 1.bmp and the incorrectly recalled image is 8.bmp.

Figures 5a–5i present the results of examining whether the original images could be accurately recalled when the learned and memorized images were presented to the Recall Net with one of the nine missing-region filters applied. However, incorrect recall has occurred with every type of incomplete image. The difference in $q_j^p$ values between correctly recalled images and incorrectly recalled images ranged from $192.81 \sim 16.81$. Given these results, the proposed model, "Cue Ball-Recall Net," does not fully achieve error-free recall for any of the nine types of missing-region filters. To clarify this situation, we introduce a judgment table for determining whether the images initially learned and memorized were correctly recalled. This table is presented in Table 1.

**0.bmp presented**

| | Missing image pattern | | | | | | | | | |
|---|---|---|---|---|---|---|---|---|---|---|
| Recalled Image File | CT36% | CB36% | CL36% | CR36% | CC36% | LT36% | TR36% | BL36% | BR36% | Total |
| **0.bmp** | | 1 | | 1 | 1 | | 1 | 1 | 1 | 6 |
| 1.bmp | | | 1 | | | 1 | | | | 2 |
| 2.bmp | | | | | | | | | | 0 |
| 3.bmp | | | | | | | | | | 0 |
| 4.bmp | | | | | | | | | | 0 |
| 5.bmp | 1 | | | | | | | | | 1 |
| 6.bmp | | | | | | | | | | 0 |
| 7.bmp | | | | | | | | | | 0 |
| 8.bmp | | | | | | | | | | 0 |
| 9.bmp | | | | | | | | | | 0 |

**1.bmp presented**

| | Missing image pattern | | | | | | | | | |
|---|---|---|---|---|---|---|---|---|---|---|
| Recalled Image File | CT36% | CB36% | CL36% | CR36% | CC36% | LT36% | TR36% | BL36% | BR36% | Total |
| 0.bmp | | | | | | | | | | 0 |
| **1.bmp** | 1 | | | 1 | | 1 | 1 | | | 4 |
| 2.bmp | | | | | | | | | | 0 |
| 3.bmp | | | | | | | | | | 0 |
| 4.bmp | | | | | | | | | | 0 |
| 5.bmp | | | 1 | | 1 | | | | | 2 |
| 6.bmp | | | | | | | | | | 0 |
| 7.bmp | | | | | | | | | | 0 |
| 8.bmp | | 1 | | | | | | 1 | 1 | 3 |
| 9.bmp | | | | | | | | | | 0 |

**2.bmp presented**

| | Missing image pattern | | | | | | | | | |
|---|---|---|---|---|---|---|---|---|---|---|
| Recalled Image File | CT36% | CB36% | CL36% | CR36% | CC36% | LT36% | TR36% | BL36% | BR36% | Total |
| 0.bmp | | | | | | | | | | 0 |
| 1.bmp | 1 | | 1 | | | | | | | 2 |
| **2.bmp** | | 1 | | 1 | 1 | 1 | | 1 | 1 | 6 |
| 3.bmp | | | | | | | | | | 0 |
| 4.bmp | | | | | | | 1 | | | 1 |
| 5.bmp | | | | | | | | | | 0 |
| 6.bmp | | | | | | | | | | 0 |
| 7.bmp | | | | | | | | | | 0 |
| 8.bmp | | | | | | | | | | 0 |
| 9.bmp | | | | | | | | | | 0 |

**3.bmp presented**

| | Missing image pattern | | | | | | | | | |
|---|---|---|---|---|---|---|---|---|---|---|
| Recalled Image File | CT36% | CB36% | CL36% | CR36% | CC36% | LT36% | TR36% | BL36% | BR36% | Total |
| 0.bmp | | | | | | | | | | 0 |
| 1.bmp | 1 | | 1 | | | 1 | | | | 3 |
| 2.bmp | | 1 | | | | | | | | 1 |
| **3.bmp** | | | | 1 | 1 | | 1 | 1 | 1 | 5 |
| 4.bmp | | | | | | | | | | 0 |
| 5.bmp | | | | | | | | | | 0 |
| 6.bmp | | | | | | | | | | 0 |
| 7.bmp | | | | | | | | | | 0 |
| 8.bmp | | | | | | | | | | 0 |
| 9.bmp | | | | | | | | | | 0 |

**4.bmp presented**

| | Missing image pattern | | | | | | | | | |
|---|---|---|---|---|---|---|---|---|---|---|
| Recalled Image File | CT36% | CB36% | CL36% | CR36% | CC36% | LT36% | TR36% | BL36% | BR36% | Total |
| 0.bmp | | | | | | | | | | 0 |
| 1.bmp | | | | | | | 1 | | | 1 |
| 2.bmp | | | | | | | | | | 0 |
| 3.bmp | | | | | | | | | | 0 |
| **4.bmp** | 1 | | | | | 1 | | 1 | | 3 |
| **5.bmp** | | | 1 | 1 | 1 | | | | | 3 |
| 6.bmp | | | | | | | | | | 0 |
| 7.bmp | | | | | | | | | | 0 |
| 8.bmp | | 1 | | | | | | | 1 | 2 |
| 9.bmp | | | | | | | | | | 0 |

**5.bmp presented**

| | Missing image pattern | | | | | | | | | |
|---|---|---|---|---|---|---|---|---|---|---|
| Recalled Image File | CT36% | CB36% | CL36% | CR36% | CC36% | LT36% | TR36% | BL36% | BR36% | Total |
| 0.bmp | | | | | | | | | | 0 |
| 1.bmp | | | | | | | 1 | | | 1 |
| 2.bmp | | | | | | | | | | 0 |
| 3.bmp | | | | | | | | | | 0 |
| 4.bmp | | | | | | 1 | | | | 1 |
| **5.bmp** | 1 | 1 | 1 | 1 | 1 | | | 1 | | 6 |
| 6.bmp | | | | | | | | | | 0 |
| 7.bmp | | | | | | | | | | 0 |
| 8.bmp | | | | | | | | | 1 | 1 |
| 9.bmp | | | | | | | | | | 0 |

**6.bmp presented**

| | Missing image pattern | | | | | | | | | |
|---|---|---|---|---|---|---|---|---|---|---|
| Recalled Image File | CT36% | CB36% | CL36% | CR36% | CC36% | LT36% | TR36% | BL36% | BR36% | Total |
| 0.bmp | | | | | | | | | | 0 |
| 1.bmp | | | | | | | | | | 0 |
| 2.bmp | | | | | | | | | | 0 |
| 3.bmp | | | | | | | | | | 0 |
| 4.bmp | | | | | | | | | | 0 |
| 5.bmp | | | | | | | | | | 0 |
| **6.bmp** | | 1 | 1 | | 1 | | | 1 | 1 | 5 |
| 7.bmp | 1 | | | 1 | | 1 | 1 | | | 4 |
| 8.bmp | | | | | | | | | | 0 |
| 9.bmp | | | | | | | | | | 0 |

**7.bmp presented**

| | Missing image pattern | | | | | | | | | |
|---|---|---|---|---|---|---|---|---|---|---|
| Recalled Image File | CT36% | CB36% | CL36% | CR36% | CC36% | LT36% | TR36% | BL36% | BR36% | Total |
| 0.bmp | | | | | | | | | | 0 |
| 1.bmp | | | | | | | | | | 0 |
| 2.bmp | | | | | | | | | | 0 |
| 3.bmp | | | | | | | | | | 0 |
| 4.bmp | | | | | | | | | | 0 |
| 5.bmp | | | | | | | | | | 0 |
| 6.bmp | | | | | | | | | | 0 |
| **7.bmp** | 1 | 1 | 1 | 1 | 1 | 1 | 1 | 1 | 1 | 9 |
| 8.bmp | | | | | | | | | | 0 |
| 9.bmp | | | | | | | | | | 0 |

**8.bmp presented**

| | Missing image pattern | | | | | | | | | |
|---|---|---|---|---|---|---|---|---|---|---|
| Recalled Image File | CT36% | CB36% | CL36% | CR36% | CC36% | LT36% | TR36% | BL36% | BR36% | Total |
| 0.bmp | | | | | | | | | | 0 |
| 1.bmp | | | | | | | 1 | | | 1 |
| 2.bmp | | | | | | | | | | 0 |
| 3.bmp | | | | | | | | | | 0 |
| 4.bmp | 1 | | | | | 1 | | | | 2 |
| 5.bmp | | | 1 | | 1 | | | | | 2 |
| 6.bmp | | | | | | | | | | 0 |
| 7.bmp | | | | | | | | | | 0 |
| **8.bmp** | | 1 | | 1 | | | | 1 | 1 | 4 |
| 9.bmp | | | | | | | | | | 0 |

**9.bmp presented**

| | Missing image pattern | | | | | | | | | |
|---|---|---|---|---|---|---|---|---|---|---|
| Recalled Image File | CT36% | CB36% | CL36% | CR36% | CC36% | LT36% | TR36% | BL36% | BR36% | Total |
| 0.bmp | | | | | | | | | | 0 |
| 1.bmp | | | | | | | | | | 0 |
| 2.bmp | | | | | | | | | | 0 |
| 3.bmp | | | | | | | | | | 0 |
| 4.bmp | | | | | | | | | | 0 |
| 5.bmp | | | | | | | | | | 0 |
| 6.bmp | | | | | | | | | | 0 |
| 7.bmp | | | | | | | | | | 0 |
| 8.bmp | | | | | | | | | | 0 |
| **9.bmp** | 1 | 1 | 1 | 1 | 1 | 1 | 1 | 1 | 1 | 9 |

Table.1: A decision table for identifying which image from among a set of presented, previously learned and stored images, has been recalled with the highest $q_j^p$ value. For example, in the first graph (at the top-left corner), the label "Present 0.bmp" indicates the case where 0.bmp, an image that has already been learned and memorized in memory, is presented. In this case, the maximum number of times the $q_i^p$ value reached its peak was 6, which has been observed when "0.bmp" was presented (as shown in the "Total" column). Based on the result, it can be judged that the system recalled 0.bmp, which it had previously learned and memorized, where, a "1" is listed in the column corresponding to the missing-data filter that yielded the highest $q_i^p$ value. In this table, for cases where the presented image and the recalled image match (indicated in reddish-brown in the image files on the far left), 7.bmp and 9.bmp show the highest frequency of the value "1" across all nine types of missing-region filters (with a total of 9 occurrences each), followed by 0.bmp, 2.bmp, and 5.bmp, each with 6 occurrences. Regarding the presented image 4.bmp, it was not possible to reach a conclusion, as both 4.bmp and 5.bmp were the "Total" of three times (indicated by the blue color of the filenames).

Table.1 shows which Cue neuron achieved the highest $q_i^p$ value when each of the ten learned and stored images was presented to the Recall Net after one of the nine missing-region filters had been applied. The image recalled by the Cue neuron is can be identification by the index $i$. For example, the label "0.bmp presented" in the first graph (top-left corner) indicates that the image 0.bmp, which has already been learned and stored in memory, is being presented. In this case, 0.bmp yielded the maximum value of $q_i^p$ for 6 of the missing-region filters (as shown in the "Total" column). In other words, these results indicate that when 0.bmp is presented, it is able to judge that the system is able to correctly recall it based on information it has previously learned and memorized, where, a "1" has been entered in the column corresponding to the missing-data filter that yielded the highest $q_i^p$ value. In this table, the recalled images, specifically 7.bmp and 9.bmp, have the highest count of "1"s across the nine missing-region filters (with a total of nine each), followed by 0.bmp, 2.bmp, and 5.bmp, which each have a count of six (The image filename on the far left is displayed in a reddish-brown color.). In other words, it can be determined that these presented image files have been successfully recalled. Therefore, these results indicate that when 10 incomplete images have been presented to the system, 9 of them have been correctly identified as images that have already been learned and memorized. However, regarding the presented image 4.bmp, it was not possible to reach a conclusion, as both 4.bmp and 5.bmp were the "Total" of three times (indicated by the blue color of the filenames). Even when the complete, intact version of the image 4.bmp is presented, it is misremembered as 1.bmp. This suggests that 4.bmp may be an image that is particularly difficult for the proposed system to recall correctly. We will discuss this in the next section as well.

## 4. Conclusions and Discussion

This paper serves as a follow-up to the research on the "Cue Ball-Recall Net" [2–7] presented in [1]. We report here on an investigation into the recall process that occurs when a previously learned and stored complete (i.e., intact) image is presented in a partially incomplete state [8]. Since the system which have presented in this paper is classified as an associative memory model [1–7, 10–17], a key aspect of its functionality lies in its ability to recall an original image when provided with only partial information, rather than the entire image.

Therefore, in this paper, we researched the recall performance of the system by presenting incomplete images consisting of only 36% of the original learned and stored images. For the 36% portion, we have prepared a total of nine presentation locations, including areas such as the far right and the left bottom edge (see Appendices B1–B9). As detailed in Chapter 3, simulation results for images with 36% data loss indicate that, regardless of which missing-region filter has been employed, there was not a single instance in which the recall judgment has been correctly made for all 10 images. Identifying various missing-region filters that would result in correct recall judgment for all images would be a rather complicated task. As a result, and as a expediency measure, we have introduced four additional types of "missing-region filters," as shown in Figure 6 (top-left 64%, top-right 64%, bottom-left 64%, and bottom-right 64%), which are presented in Figure.6.

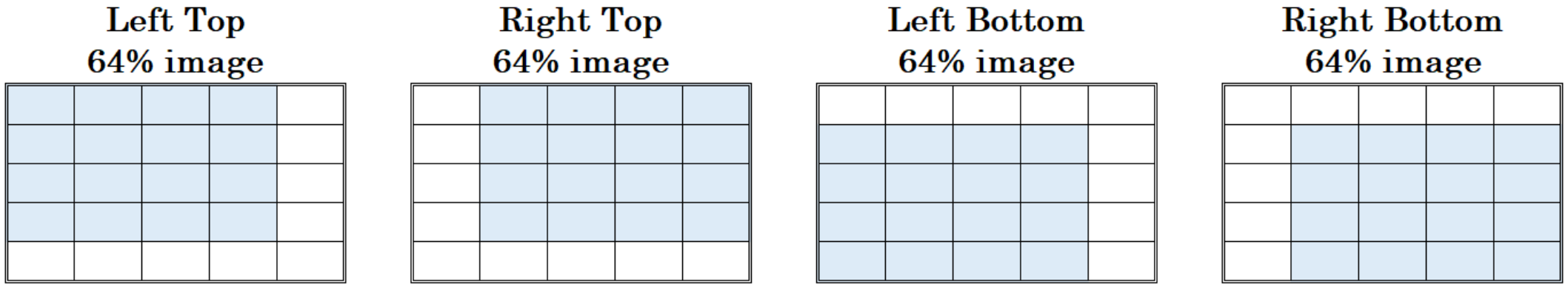

Figure.6: Layout of a missing-region filter (64% visible). The light blue area represents the window through which the image is displayed. This area accounts for 64% of the entire image, while the remaining 36% is filled with white.

The judgement table for these missing-region filters is presented in Table 2. In addition, the images to which the 64% missing-region filters were applied are provided in Appendices C1–C4.

| **0.bmp presented** | Missing image pattern | | | | |
| --- | --- | --- | --- | --- | --- |
| Recalled Image File | TL64% | TR64% | BL64% | BR64% | Total |
| **0.bmp** | | 1 | 1 | 1 | 3 |
| 1.bmp | 1 | | | | 1 |
| 2.bmp | | | | | 0 |
| 3.bmp | | | | | 0 |
| 4.bmp | | | | | 0 |
| 5.bmp | | | | | 0 |
| 6.bmp | | | | | 0 |
| 7.bmp | | | | | 0 |
| 8.bmp | | | | | 0 |
| 9.bmp | | | | | 0 |

| **1.bmp presented** | Missing image pattern | | | | |
| --- | --- | --- | --- | --- | --- |
| Recalled Image File | TL64% | TR64% | BL64% | BR64% | Total |
| 0.bmp | | | | | 0 |
| **1.bmp** | 1 | 1 | 1 | 1 | 4 |
| 2.bmp | | | | | 0 |
| 3.bmp | | | | | 0 |
| 4.bmp | | | | | 0 |
| 5.bmp | | | | | 0 |
| 6.bmp | | | | | 0 |
| 7.bmp | | | | | 0 |
| 8.bmp | | | | | 0 |
| 9.bmp | | | | | 0 |

| **2.bmp presented** | Missing image pattern | | | | |
| --- | --- | --- | --- | --- | --- |
| Recalled Image File | TL64% | TR64% | BL64% | BR64% | Total |
| 0.bmp | | | | | 0 |
| **1.bmp** | 1 | 1 | | | 2 |
| **2.bmp** | | | 1 | 1 | 2 |
| 3.bmp | | | | | 0 |
| 4.bmp | | | | | 0 |
| 5.bmp | | | | | 0 |
| 6.bmp | | | | | 0 |
| 7.bmp | | | | | 0 |
| 8.bmp | | | | | 0 |
| 9.bmp | | | | | 0 |

| **3.bmp presented** | Missing image pattern | | | | |
| --- | --- | --- | --- | --- | --- |
| Recalled Image File | TL64% | TR64% | BL64% | BR64% | Total |
| 0.bmp | | | | | 0 |
| 1.bmp | 1 | | | | 1 |
| 2.bmp | | | | | 0 |
| **3.bmp** | | 1 | 1 | 1 | 3 |
| 4.bmp | | | | | 0 |
| 5.bmp | | | | | 0 |
| 6.bmp | | | | | 0 |
| 7.bmp | | | | | 0 |
| 8.bmp | | | | | 0 |
| 9.bmp | | | | | 0 |

| **4.bmp presented** | Missing image pattern | | | | |
| --- | --- | --- | --- | --- | --- |
| Recalled Image File | TL64% | TR64% | BL64% | BR64% | Total |
| 0.bmp | | | | | 0 |
| 1.bmp | | 1 | | | 1 |
| 2.bmp | | | | | 0 |
| 3.bmp | | | | | 0 |
| 4.bmp | 1 | | | | 1 |
| **5.bmp** | | | 1 | 1 | 2 |
| 6.bmp | | | | | 0 |
| 7.bmp | | | | | 0 |
| 8.bmp | | | | | 0 |
| 9.bmp | | | | | 0 |

| **5.bmp presented** | Missing image pattern | | | | |
| --- | --- | --- | --- | --- | --- |
| Recalled Image File | TL64% | TR64% | BL64% | BR64% | Total |
| 0.bmp | | | | | 0 |
| 1.bmp | | | | | 0 |
| 2.bmp | | | | | 0 |
| 3.bmp | | | | | 0 |
| 4.bmp | | | | | 0 |
| **5.bmp** | 1 | 1 | 1 | 1 | 4 |
| 6.bmp | | | | | 0 |
| 7.bmp | | | | | 0 |
| 8.bmp | | | | | 0 |
| 9.bmp | | | | | 0 |

| **6.bmp presented** | Missing image pattern | | | | |
| --- | --- | --- | --- | --- | --- |
| Recalled Image File | TL64% | TR64% | BL64% | BR64% | Total |
| 0.bmp | | | | | 0 |
| 1.bmp | | | | | 0 |
| 2.bmp | | | | | 0 |
| 3.bmp | | | | | 0 |
| 4.bmp | | | | | 0 |
| 5.bmp | | | | | 0 |
| **6.bmp** | | | 1 | 1 | 2 |
| **7.bmp** | 1 | 1 | | | 2 |
| 8.bmp | | | | | 0 |
| 9.bmp | | | | | 0 |

| **7.bmp presented** | Missing image pattern | | | | |
| --- | --- | --- | --- | --- | --- |
| Recalled Image File | TL64% | TR64% | BL64% | BR64% | Total |
| 0.bmp | | | | | 0 |
| 1.bmp | | | | | 0 |
| 2.bmp | | | | | 0 |
| 3.bmp | | | | | 0 |
| 4.bmp | | | | | 0 |
| 5.bmp | | | | | 0 |
| 6.bmp | | | | | 0 |
| **7.bmp** | 1 | 1 | 1 | 1 | 4 |
| 8.bmp | | | | | 0 |
| 9.bmp | | | | | 0 |

| **8.bmp presented** | Missing image pattern | | | | |
| --- | --- | --- | --- | --- | --- |
| Recalled Image File | TL64% | TR64% | BL64% | BR64% | Total |
| 0.bmp | | | | | 0 |
| 1.bmp | | | | | 0 |
| 2.bmp | | | | | 0 |
| 3.bmp | | | | | 0 |
| 4.bmp | 1 | | | | 1 |
| 5.bmp | | | | | 0 |
| 6.bmp | | | | | 0 |
| 7.bmp | | | | | 0 |
| **8.bmp** | | 1 | 1 | 1 | 3 |
| 9.bmp | | | | | 0 |

| **9.bmp presented** | Missing image pattern | | | | |
| --- | --- | --- | --- | --- | --- |
| Recalled Image File | TL64% | TR64% | BL64% | BR64% | Total |
| 0.bmp | | | | | 0 |
| 1.bmp | | | | | 0 |
| 2.bmp | | | | | 0 |
| 3.bmp | | | | | 0 |
| 4.bmp | | | | | 0 |
| 5.bmp | | | | | 0 |
| 6.bmp | | | | | 0 |
| 7.bmp | | | | | 0 |
| 8.bmp | | | | | 0 |
| **9.bmp** | 1 | 1 | 1 | 1 | 4 |

Table.2: Judgement Table for Identifying the Recalled Image from the Presented Learned and Stored Image (64%version). When the missing-region filter was applied to the provided image 2.bmp, the "Total" count of cases, across both 2.bmp and 1.bmp, where the $q_i^p$ value was highest resulted in a value of "2"; consequently, it became impossible to determine which of the two has been the correct recalled image. When the presented image is 4.bmp, the recalled image has been determined to be 5.bmp. When the presented image is 6.bmp, the "Total" counts of the highest $q_i^p$ values for 6.bmp and 7.bmp are equal, making it has been reached a state where it impossible to determine which one is the correct recalled image.

The specifications in Table.2 are identical to those in Table.1. As shown in Table.2, the rate of false recollection judgments has been higher when 64% of each image was visible compared to when only 36% has been visible. In this table, three of the presented files are classified as instances of false recall (the recalled file names are shown in blue). When the missing-region filter has been applied to the provided image 2.bmp, the "Total" count for the case where the $q_i^p$ value is maximized for both 2.bmp and 1.bmp has been found to be 2. Consequently, it has become impossible to determine which of the two images has been correctly recalled. When the presented image is 4.bmp, the recalled image has been determined to be 5.bmp. When the presented image is 6.bmp, the "Total" counts of the highest $q_i^p$ values for 6.bmp and 7.bmp are equal, making it has been impossible to determine which one is the correct recalled image. For the remaining seven files, the judgement indicated that the presented images were each correctly recalled. In other words, the correct judgement rate was approximately 70%. In comparison, the correct judgement rate for the missing-region filters with 36% visibility was 90%.

Finally, let us present the combined results for the condition with a 36% visibility rate (Table 1) and the condition with a 64% visibility rate (Table 2), where Table.3 presents the sums of the "Total" values in the rightmost columns of Tables 1 and 2.

**0.bmp preseneted**

| Recalled Image File | Total 36% | Total 64% | Total |
|---|---|---|---|
| **0.bmp** | 6 | 3 | 9 |
| 1.bmp | 2 | 1 | 3 |
| 2.bmp | 0 | 0 | 0 |
| 3.bmp | 0 | 0 | 0 |
| 4.bmp | 0 | 0 | 0 |
| 5.bmp | 1 | 0 | 1 |
| 6.bmp | 0 | 0 | 0 |
| 7.bmp | 0 | 0 | 0 |
| 8.bmp | 0 | 0 | 0 |
| 9.bmp | 0 | 0 | 0 |

**1.bmp preseneted**

| Recalled Image File | Total 36% | Total 64% | Total |
|---|---|---|---|
| 0.bmp | 0 | 0 | 0 |
| **1.bmp** | 4 | 4 | 8 |
| 2.bmp | 0 | 0 | 0 |
| 3.bmp | 0 | 0 | 0 |
| 4.bmp | 0 | 0 | 0 |
| 5.bmp | 2 | 0 | 2 |
| 6.bmp | 0 | 0 | 0 |
| 7.bmp | 0 | 0 | 0 |
| 8.bmp | 3 | 0 | 3 |
| 9.bmp | 0 | 0 | 0 |

**2.bmp preseneted**

| Recalled Image File | Total 36% | Total 64% | Total |
|---|---|---|---|
| 0.bmp | 0 | 0 | 0 |
| 1.bmp | 2 | 2 | 4 |
| **2.bmp** | 6 | 2 | 8 |
| 3.bmp | 0 | 0 | 0 |
| 4.bmp | 1 | 0 | 1 |
| 5.bmp | 0 | 0 | 0 |
| 6.bmp | 0 | 0 | 0 |
| 7.bmp | 0 | 0 | 0 |
| 8.bmp | 0 | 0 | 0 |
| 9.bmp | 0 | 0 | 0 |

**3.bmp preseneted**

| Recalled Image File | Total 36% | Total 64% | Total |
|---|---|---|---|
| 0.bmp | 0 | 0 | 0 |
| 1.bmp | 3 | 1 | 4 |
| 2.bmp | 1 | 0 | 1 |
| **3.bmp** | 5 | 3 | 8 |
| 4.bmp | 0 | 0 | 0 |
| 5.bmp | 0 | 0 | 0 |
| 6.bmp | 0 | 0 | 0 |
| 7.bmp | 0 | 0 | 0 |
| 8.bmp | 0 | 0 | 0 |
| 9.bmp | 0 | 0 | 0 |

**4.bmp preseneted**

| Recalled Image File | Total 36% | Total 64% | Total |
|---|---|---|---|
| 0.bmp | 0 | 0 | 0 |
| 1.bmp | 1 | 1 | 2 |
| 2.bmp | 0 | 0 | 0 |
| 3.bmp | 0 | 0 | 0 |
| 4.bmp | 3 | 1 | 4 |
| **5.bmp** | 3 | 2 | 5 |
| 6.bmp | 0 | 0 | 0 |
| 7.bmp | 0 | 0 | 0 |
| 8.bmp | 2 | 0 | 2 |
| 9.bmp | 0 | 0 | 0 |

**5.bmp preseneted**

| Recalled Image File | Total 36% | Total 64% | Total |
|---|---|---|---|
| 0.bmp | 0 | 0 | 0 |
| 1.bmp | 1 | 0 | 1 |
| 2.bmp | 0 | 0 | 0 |
| 3.bmp | 0 | 0 | 0 |
| 4.bmp | 1 | 0 | 1 |
| **5.bmp** | 6 | 4 | 10 |
| 6.bmp | 0 | 0 | 0 |
| 7.bmp | 0 | 0 | 0 |
| 8.bmp | 1 | 0 | 1 |
| 9.bmp | 0 | 0 | 0 |

**6.bmp preseneted**

| Recalled Image File | Total 36% | Total 64% | Total |
|---|---|---|---|
| 0.bmp | 0 | 0 | 0 |
| 1.bmp | 0 | 0 | 0 |
| 2.bmp | 0 | 0 | 0 |
| 3.bmp | 0 | 0 | 0 |
| 4.bmp | 0 | 0 | 0 |
| 5.bmp | 0 | 0 | 0 |
| **6.bmp** | 5 | 2 | 7 |
| 7.bmp | 4 | 2 | 6 |
| 8.bmp | 0 | 0 | 0 |
| 9.bmp | 0 | 0 | 0 |

**7.bmp preseneted**

| Recalled Image File | Total 36% | Total 64% | Total |
|---|---|---|---|
| 0.bmp | 0 | 0 | 0 |
| 1.bmp | 0 | 0 | 0 |
| 2.bmp | 0 | 0 | 0 |
| 3.bmp | 0 | 0 | 0 |
| 4.bmp | 0 | 0 | 0 |
| 5.bmp | 0 | 0 | 0 |
| 6.bmp | 0 | 0 | 0 |
| **7.bmp** | 9 | 4 | 13 |
| 8.bmp | 0 | 0 | 0 |
| 9.bmp | 0 | 0 | 0 |

**8.bmp preseneted**

| Recalled Image File | Total 36% | Total 64% | Total |
|---|---|---|---|
| 0.bmp | 0 | 0 | 0 |
| 1.bmp | 1 | 0 | 1 |
| 2.bmp | 0 | 0 | 0 |
| 3.bmp | 0 | 0 | 0 |
| 4.bmp | 2 | 1 | 3 |
| 5.bmp | 2 | 0 | 2 |
| 6.bmp | 0 | 0 | 0 |
| 7.bmp | 0 | 0 | 0 |
| **8.bmp** | 4 | 3 | 7 |
| 9.bmp | 0 | 0 | 0 |

**9.bmp preseneted**

| Recalled Image File | Total 36% | Total 64% | Total |
|---|---|---|---|
| 0.bmp | 0 | 0 | 0 |
| 1.bmp | 0 | 0 | 0 |
| 2.bmp | 0 | 0 | 0 |
| 3.bmp | 0 | 0 | 0 |
| 4.bmp | 0 | 0 | 0 |
| 5.bmp | 0 | 0 | 0 |
| 6.bmp | 0 | 0 | 0 |
| 7.bmp | 0 | 0 | 0 |
| 8.bmp | 0 | 0 | 0 |
| **9.bmp** | 9 | 4 | 13 |

Table.3: Judgement Table for Evaluating Correct Recall of Learned and Stored Images (Combined Results for 36% and 64% Visibility Conditions). By combining the results for the 36% and 64% visibility conditions, correct judgement has been achieved for all presented image files except 4.bmp. For the provided image "4.bmp," a correct determination could not be obtained.

Table.3 presents a combined judgement table based on the results in Table.1 (36% visibility) and Table.2 (64% visibility). In this table, the "Total" column at the far right of Table 1 and Table 2 has been relabeled as "Total 36%" and "Total 64%," respectively, with their combined sum presented as "Total." The final determination is based on which of these "Total" values is the largest. As shown in Table 3, by combining the results for the 36% and 64% visibility conditions, correct judgement has been achieved for all presented image files except 4.bmp. On the other hand, for the provided image 4.bmp,"a correct determination could not be obtained.

Regarding the recall of images by the Cue neurons that had learned and stored them, it has been difficult to find a combination of missing-region filters with different visibility ratios that resulted in successful recall for all images. Increasing the variety of filters for missing-data regions could potentially improve the recall rate. However, this would likely necessitate a more complex and time-consuming process. Of course, similar difficulties can also occur in human memory recall, so this result can be considered quite natural. Nevertheless, it may be worthwhile to develop a new approach to image recall. This remains a topic for future research.

## Acknowledgments

The simulations and manuscript preparation for this study were carried out in the general-use reading area of the Kobe University Library for Human Development Sciences. The author would like to express sincere gratitude to the library for providing a place to conduct this research.

# Appendix A

The ten original images [8] without missing portions used in this study are shown below. The labels, such as 0.bmp, displayed below each image indicate the corresponding image filenames.

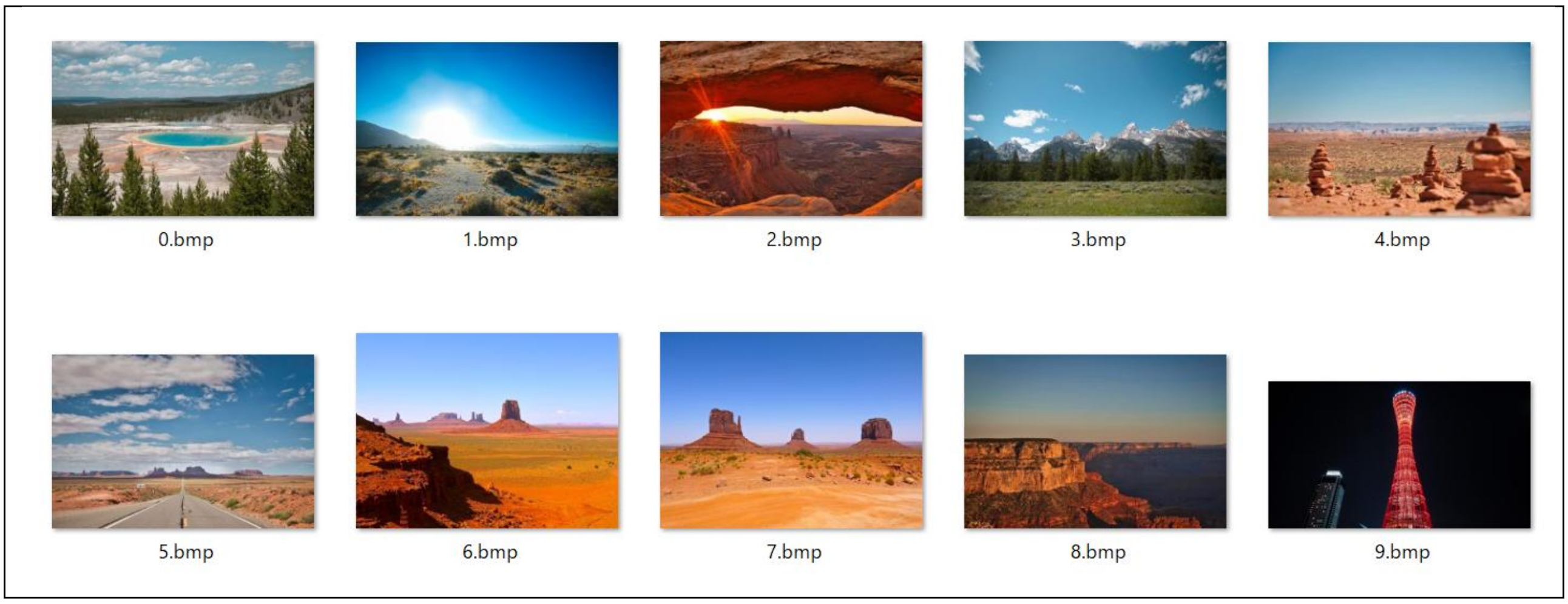

# Appendix B1

The images with only the Center Top 36% visible.

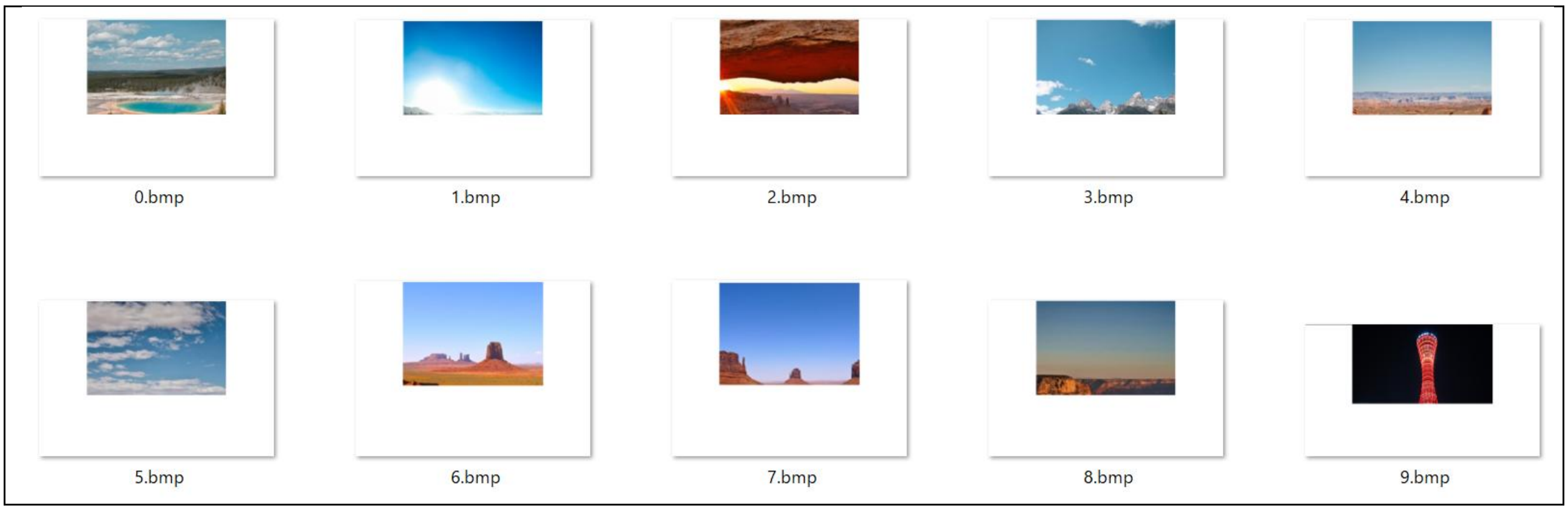

# Appendix B2

The images with only the Center Bottom 36% visible.

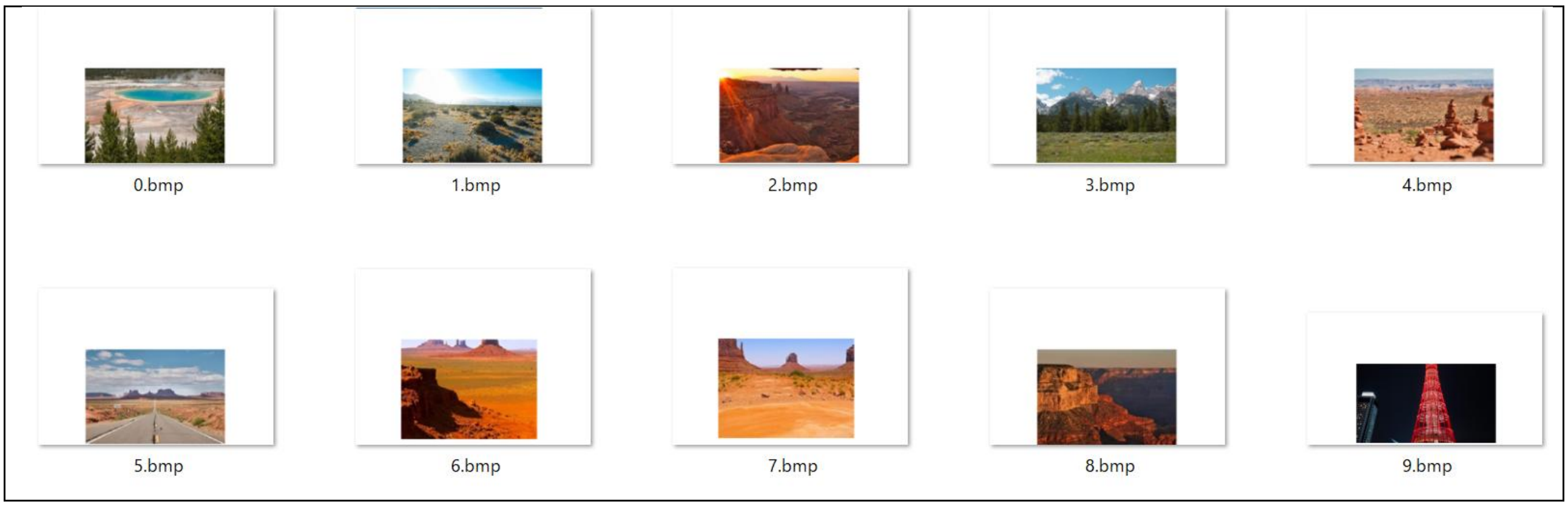

## Appendix B3

The images with only the Center Left 36% visible.

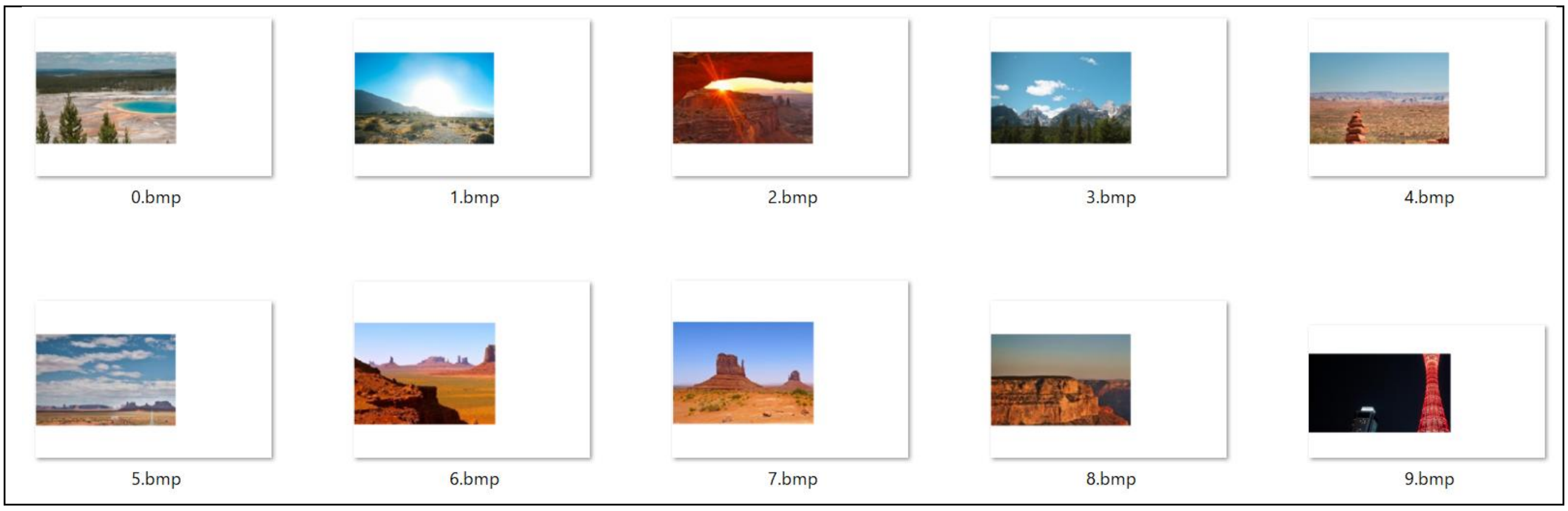

## Appendix B4

The images with only the Center Right 36% visible.

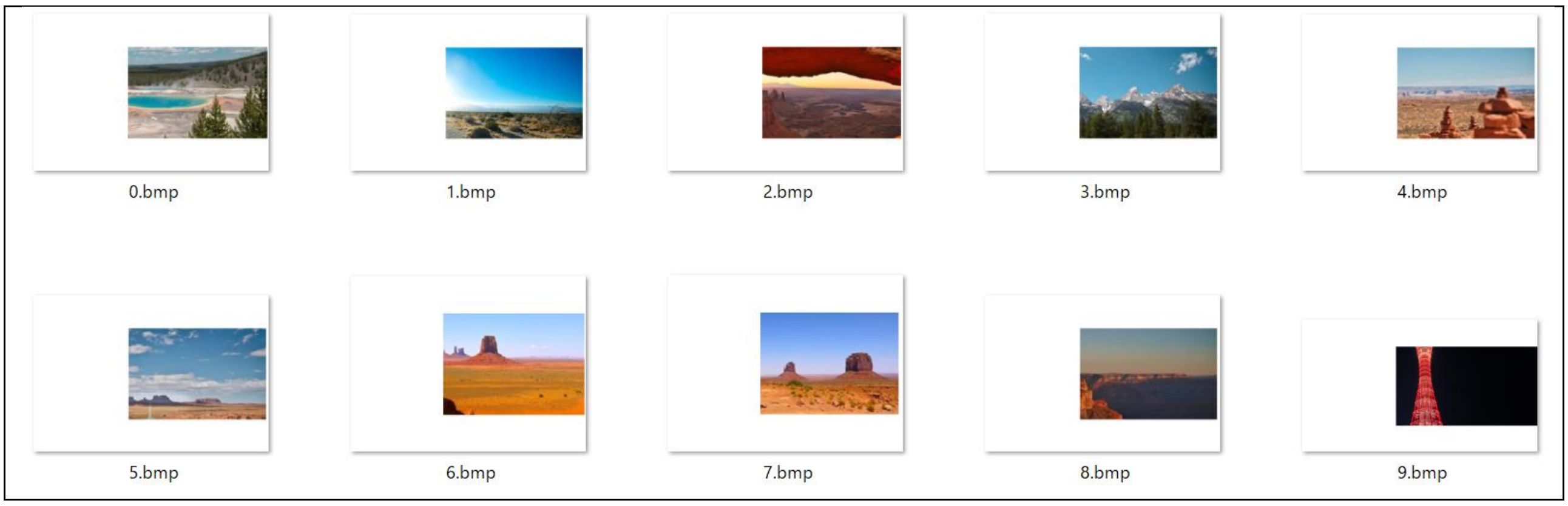

## Appendix B5

The images with only the Center Center 36% visible.

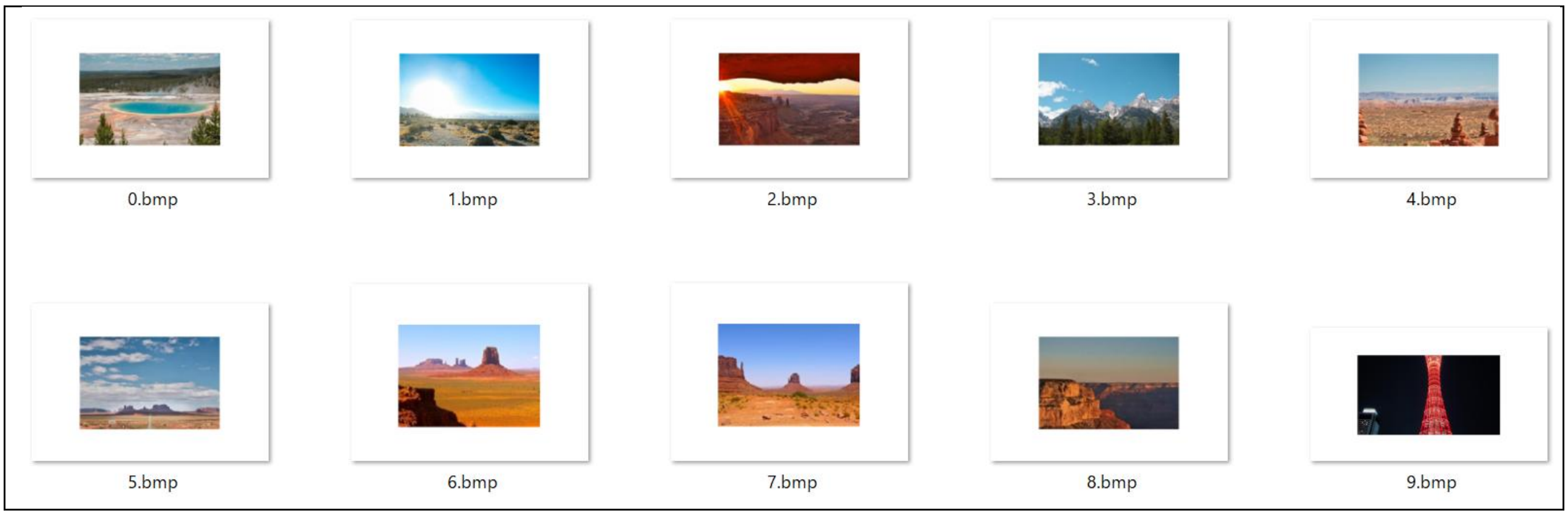

# Appendix B6

The images with only the Top Left 36% visible.

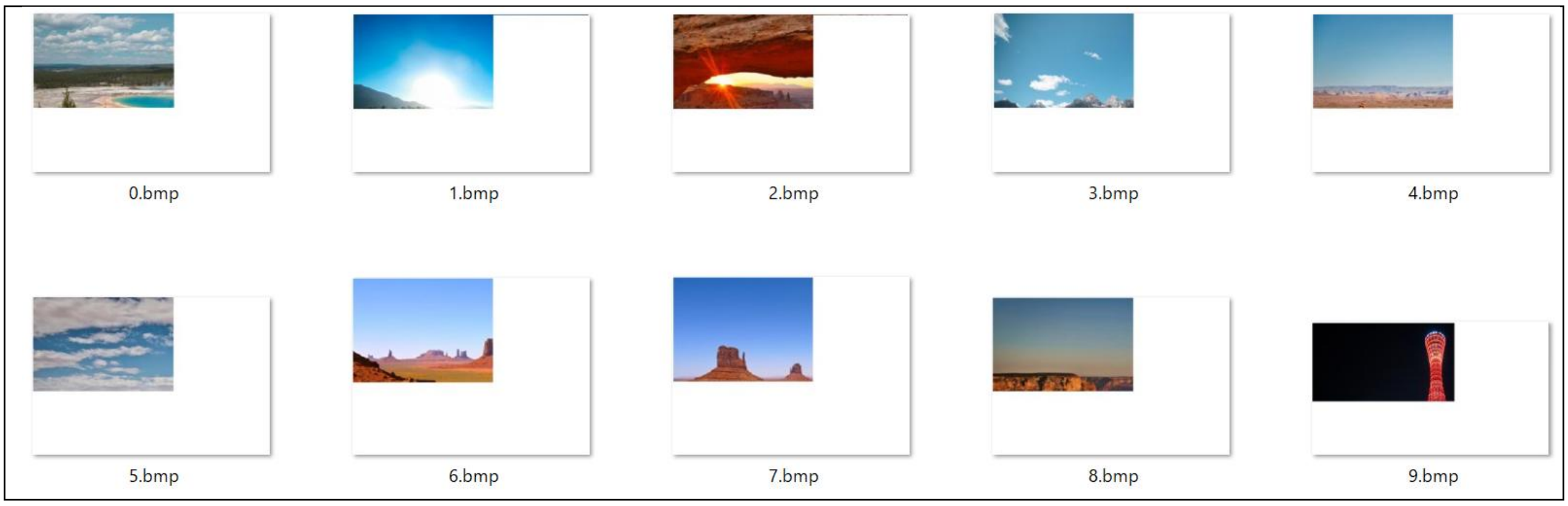

# Appendix B7

The images with only the Top Right 36% visible.

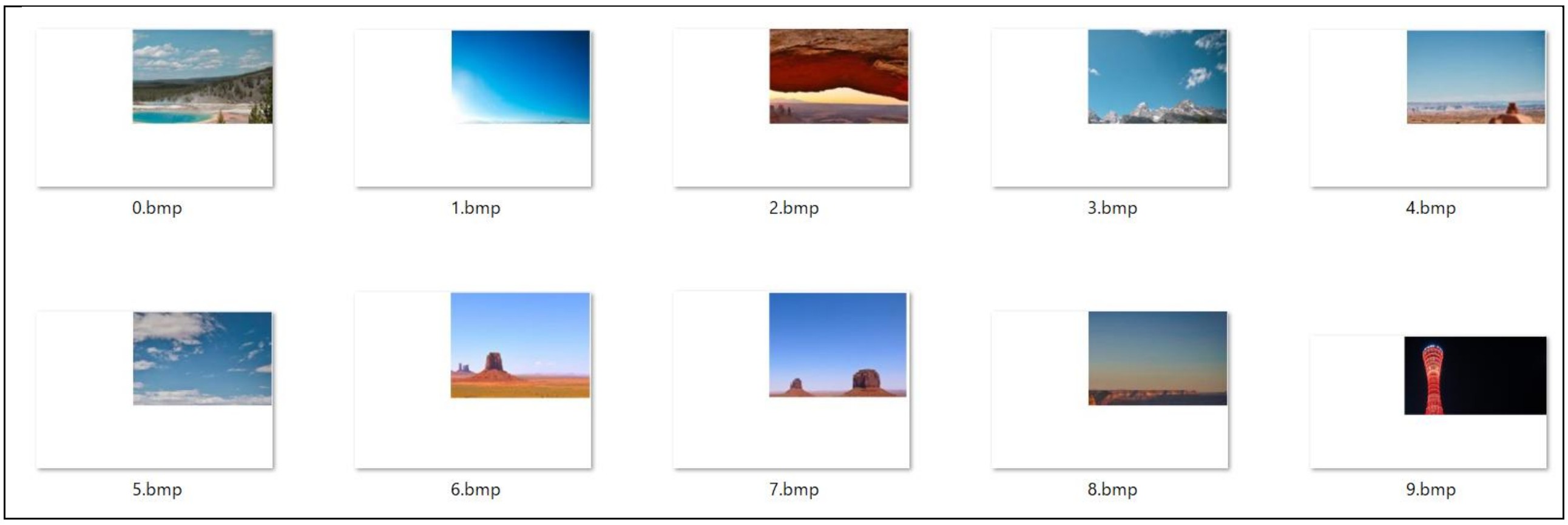

# Appendix B8

The images with only the Bottom Left 36% visible.

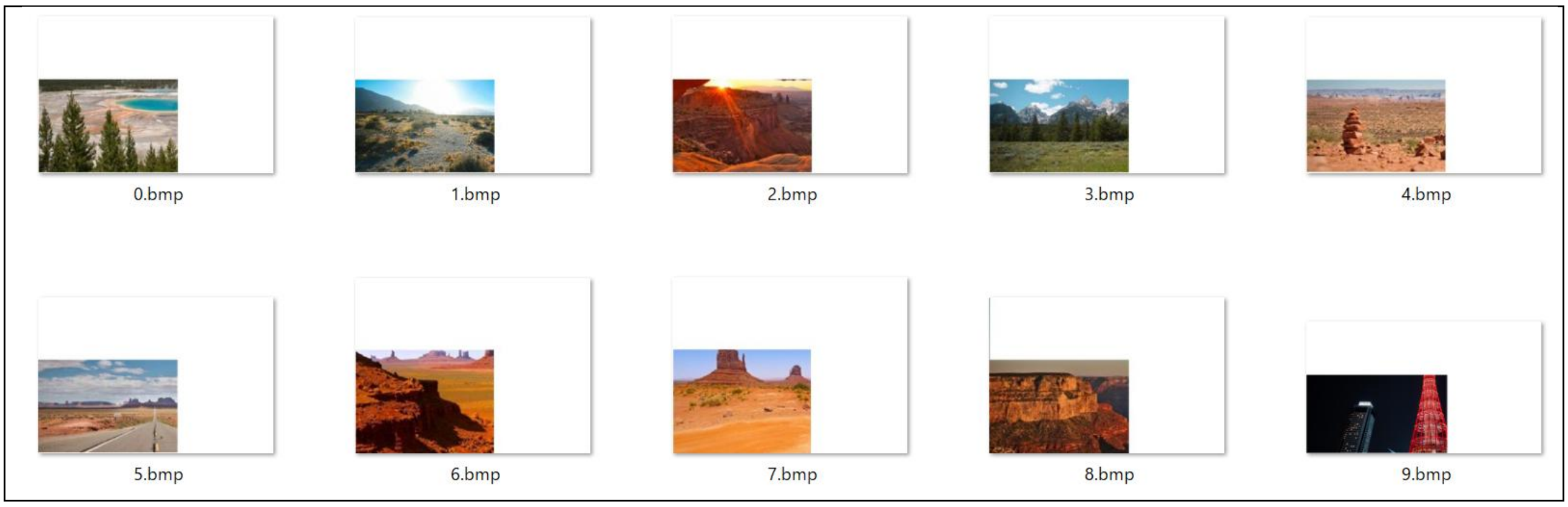

# Appendix B9

The images with only the Bottom Right 36% visible.

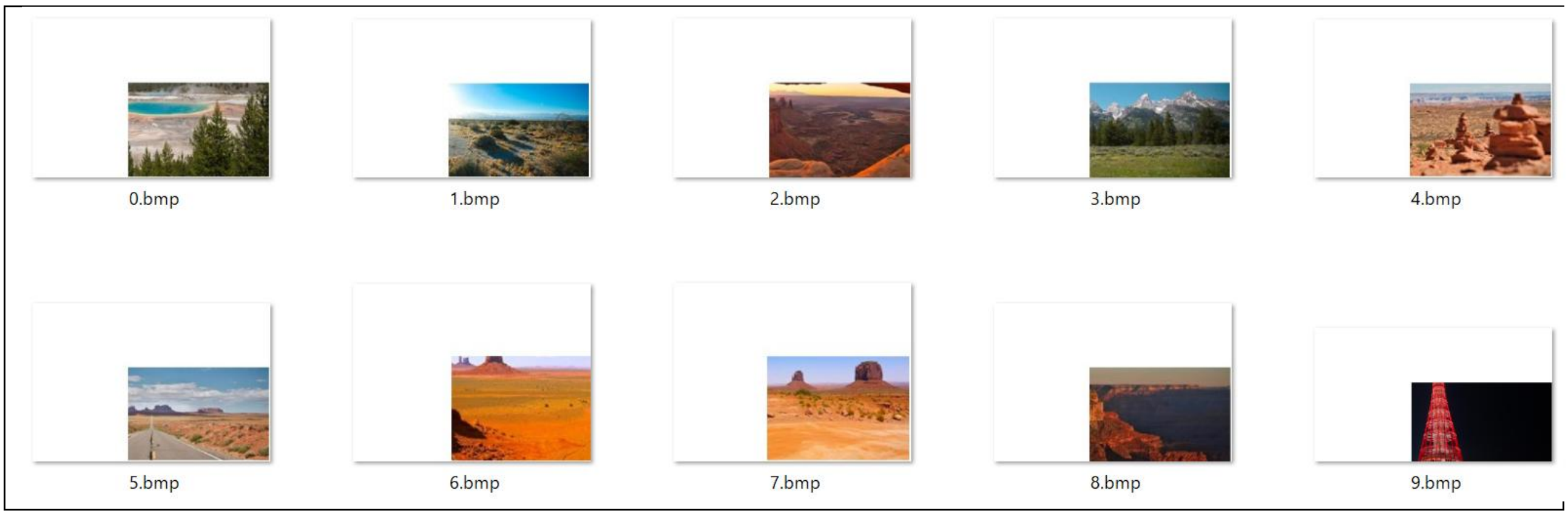

# Appendix C1

The images with only the Top Left 64% visible.

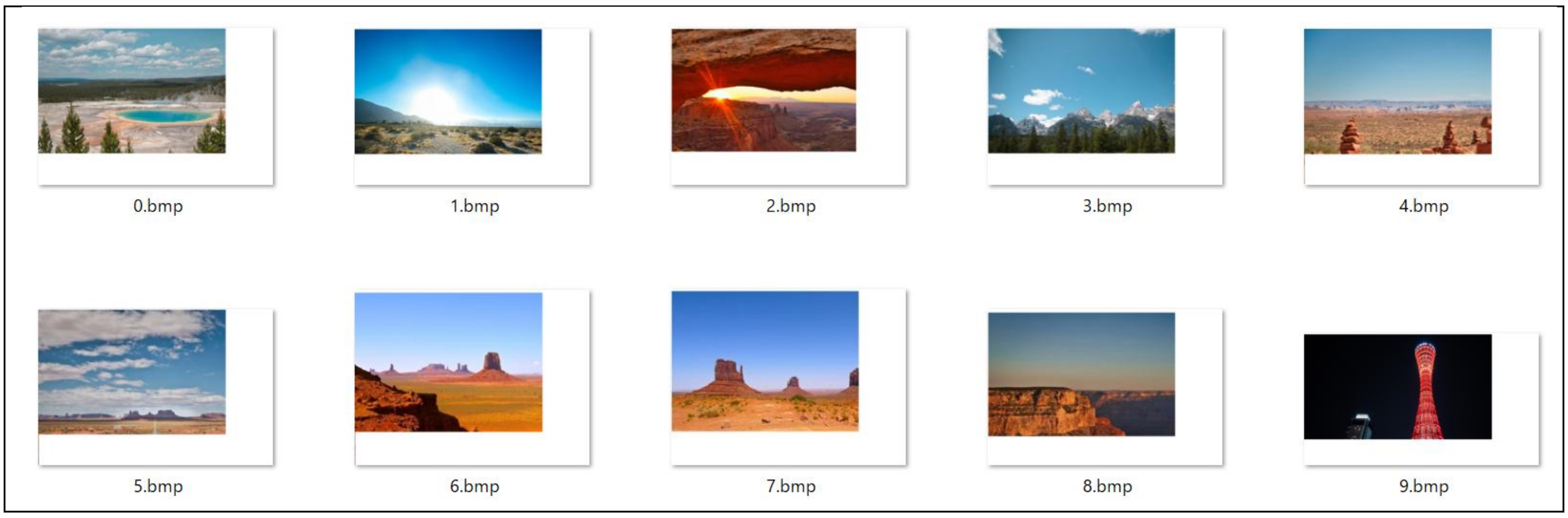

# Appendix C2

The images with only the Top Right 64% visible.

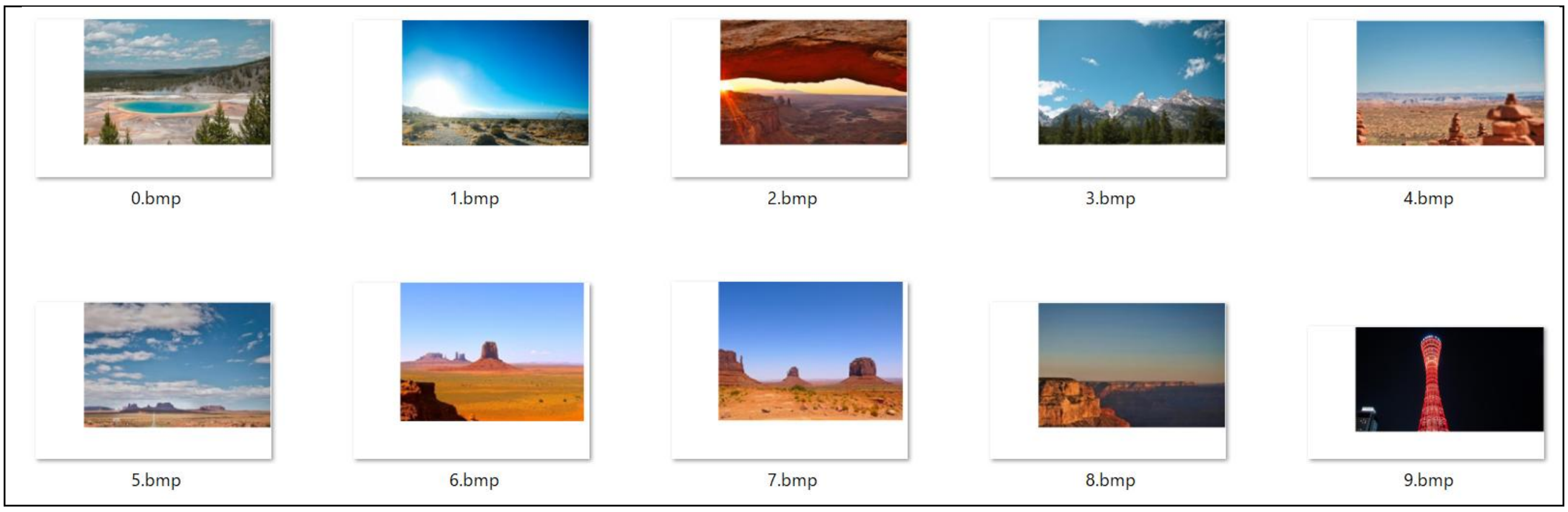

## Appendix C3

The images with only the Bottom Left 64% visible.

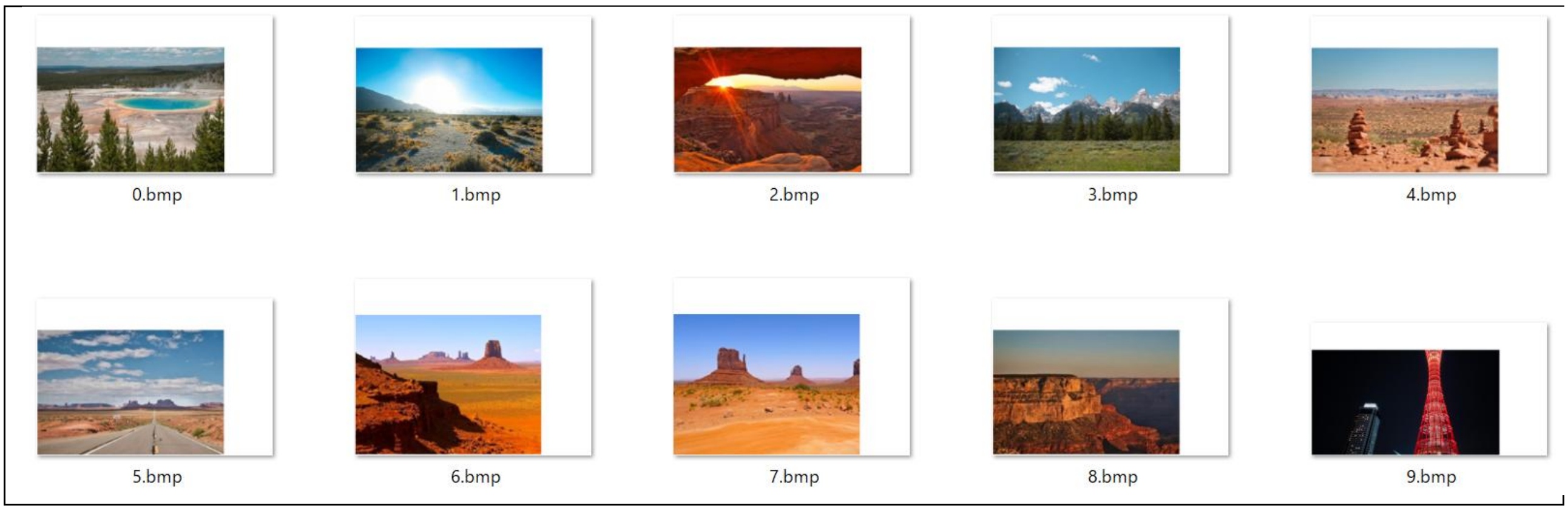

## Appendix C4

The images with only the Bottom Right 64% visible.

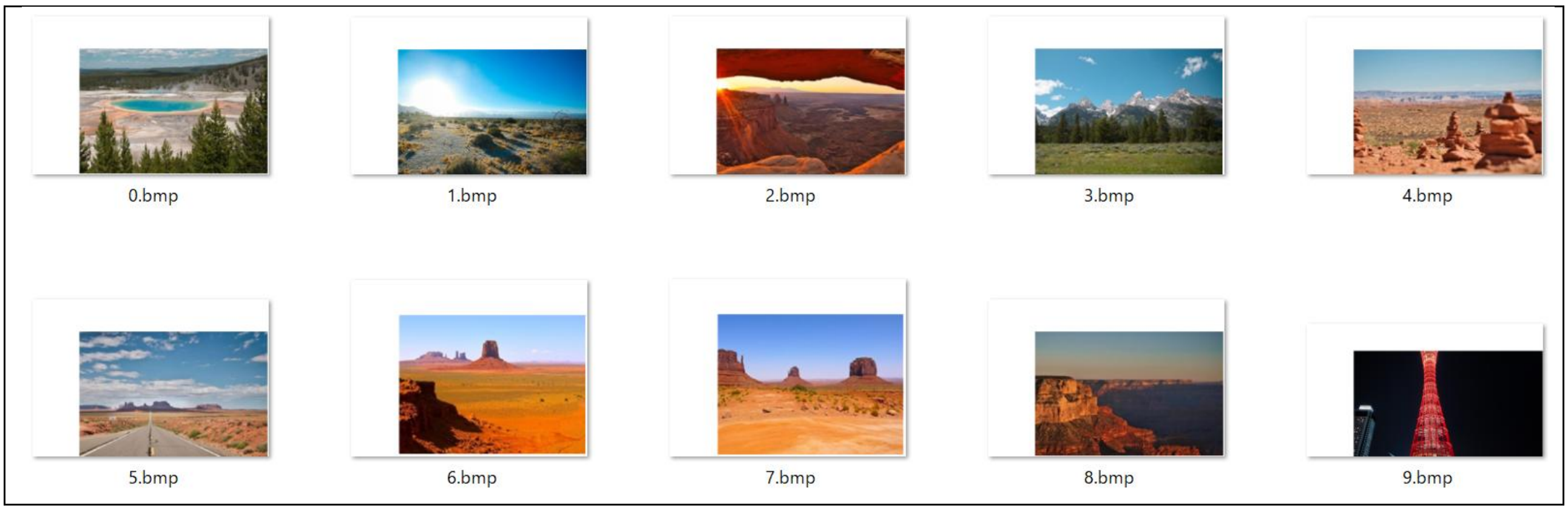